\documentclass{article}
\usepackage{iclr2027_conference,times}

\usepackage{amsmath,amsfonts,bm}

\def\eqref#1{equation~\ref{#1}}

\def\1{\bm{1}}

\DeclareMathAlphabet{\mathsfit}{\encodingdefault}{\sfdefault}{m}{sl}
\SetMathAlphabet{\mathsfit}{bold}{\encodingdefault}{\sfdefault}{bx}{n}

\usepackage{graphicx}
\usepackage{float}
\usepackage{hyperref}
\usepackage{url}
\usepackage{booktabs}
\usepackage{multirow}
\usepackage{listings}
\usepackage{xcolor}
\definecolor{linkblue}{rgb}{0.0,0.2,0.6}
\hypersetup{colorlinks=true,allcolors=linkblue,
  pdftitle={Help or Hinder? View Preselection in VLM-Based Zero-Shot 3D Grounding},
  pdfauthor={Wenting Xu, Kanchana Thilakarathna, Viorela Ila, Luping Zhou, Craig T. Jin}}
\usepackage{placeins}
\newcommand{\stat}[2]{\ensuremath{#1\mathbin{\pm}#2}}
\newcommand{\tabnote}[1]{\par\vspace{3pt}{\footnotesize\raggedright #1\par}}

\title{Help or Hinder? View Preselection in\\
VLM-Based Zero-Shot 3D Grounding}
\author{Wenting Xu$^{1}$, Kanchana Thilakarathna$^{2}$, Viorela Ila$^{3}$, Luping Zhou$^{1}$, Craig T. Jin$^{1}$\\
$^{1}$School of Electrical and Computer Engineering, The University of Sydney\\
$^{2}$School of Computer Science, The University of Sydney\\
$^{3}$Australian Centre for Field Robotics, The University of Sydney\\
\texttt{wenting.xu@sydney.edu.au}}

\iclrfinalcopy

\newcommand{\tabscale}{0.84}
\begin{document}
\maketitle

\begin{abstract}

Zero-shot 3D visual grounding often restricts a scanned scene to a small set
of query-relevant views before a vision--language model (VLM) makes its
grounding decision. This reduces computation but also removes potentially
valuable visual evidence before the grounding model can assess it. We
investigate whether the effect of this restriction on grounding accuracy
depends on the VLM being used. We introduce
\emph{Observe-Then-Ground} (OTG), a grounding method and controlled evaluation
protocol in which the VLM, in a single call, selects an image and localizes
the target in 2D, followed by a fixed
downstream pathway for segmentation, RGB-D lifting, and 3D instance assignment.
Only the observations supplied to the VLM are varied. Across the same nested
CLIP-ranked Top-3/6/12/24 inputs, dense Qwen3-VL checkpoints become less
accurate as the number of views increases beyond their best-performing compact
configuration, whereas GPT-5.6 and Gemini improve up to Top-12 and
remain broadly stable at Top-24. From Top-6 to Top-24, recovering previously
unseen targets accounts for the net improvement for GPT and Gemini,
whereas all dense Qwen checkpoints exhibit a decrease in mean final 3D
accuracy on targets that were already visible. For Qwen 4B, 8B, and 32B,
this degradation is primarily associated with less accurate 2D bounding-box
localization rather than a failure to select an image containing the target.
Their localization is more reliable when the selected image occupies one of the
first three positions in the input sequence, while relevance ordering,
which places the most query-relevant views first, mitigates this degradation.
These findings support compact, relevance-ordered inputs for smaller VLMs
and show that the influence of view preselection
on grounding accuracy depends on the VLM being used.

\end{abstract}

\section{Introduction}
3D visual grounding identifies the object in a scene described by a
natural-language referring expression
\citep{vedaldi_scanrefer_2020,vedaldi_referit3d_2020}. Recent zero-shot
approaches use general-purpose vision--language models (VLMs) for this task
\citep{xu_vlm-grounder_2024,drozdov_z3d_2026}. A scanned scene is
observed from many viewpoints, and grounding often requires distinguishing
among multiple plausible instances using appearance, spatial relations, and
broader scene context. The input must therefore help the model identify the
particular instance, not merely recognize its category.

Recent zero-shot systems commonly select, retrieve, or
restructure visual evidence before the VLM makes its grounding decision
\citep{xu_vlm-grounder_2024,lin_seqvlm_2025,jin_spazer_2025,
li_seeground_2025,drozdov_z3d_2026}. A small set of relevant views reduces
computation and may make the target easier to find. Yet selecting those views
also limits the evidence available for grounding. A view that appears weakly
related to the query in isolation may become useful when comparing similar
objects or resolving a spatial relation. Early preselection removes views
before the grounding VLM can assess them in that context.

This tension suggests a more basic question than choosing a single ``best''
number of views: \emph{is pre-inference evidence restriction a
model-independent preprocessing operation?} A smaller input can improve the
signal-to-clutter ratio, while a larger input can preserve observations needed
to find the target or distinguish it from alternatives. These effects need not
balance in the same way for different VLMs.

We therefore study the response to evidence restriction. Every query starts
from the same sampled RGB candidate pool. A fixed CLIP ranking defines nested
Top-$k$ inputs,
$S_3\subseteq S_6\subseteq S_{12}\subseteq S_{24}\subseteq S_{\mathrm{Full}}$.
Smaller budgets remove more observations before VLM inference; larger budgets
preserve more of the sampled scene. ``Full'' denotes the complete sampled
pool, not every ScanNet frame.

\begin{figure*}[t]
    \centering
    \includegraphics[width=\textwidth]{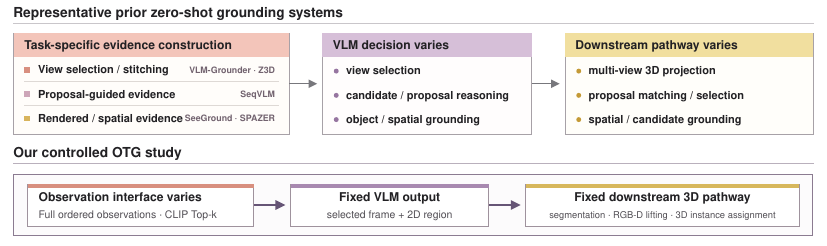}
    \caption{
    Prior zero-shot 3D grounding systems co-design the scene-to-VLM evidence, VLM
    decision format, and downstream 3D pathway; OTG varies only the observations
    given to the VLM.
    }
    \label{fig:framework_comparison}
\end{figure*}

Existing zero-shot methods vary both the evidence presented to the VLM and
the procedure that converts its decision into a 3D prediction. To separate
these choices, we introduce \emph{Observe-Then-Ground} (OTG), a grounding
method and controlled evaluation protocol. In a single call, the VLM selects
one image and localizes the target in 2D; a fixed downstream procedure then performs segmentation, RGB-D lifting,
and 3D instance assignment. The purpose of OTG here is to make changes in the
supplied observations measurable while holding the grounding contract and
downstream 3D pathway fixed (Figure~\ref{fig:framework_comparison}).

We evaluate this model $\times$ view-budget interaction using four dense
Qwen3-VL models (2B, 4B, 8B, and 32B) \citep{qwen3vl_technical_report_2025},
GPT-5.6 \citep{openai_gpt56_sol_2026}, and Gemini
\citep{google_gemini38_flash_2026}. Each receives the
same CLIP-selected Top-3/6/12/24 views \citep{radford_learning_2021}; selected backbones are also evaluated
with full observation.

Across the dense Qwen3-VL checkpoints, mean final 3D accuracy is highest
at Top-3 or Top-6 and lower at Top-24, despite 100\% target-visible recall.
In contrast, GPT-5.6 and Gemini improve up to Top-12 and remain broadly stable
at Top-24. These contrasting trends persist across two view selectors,
CLIP and SigLIP2~\citep{tschannen_siglip2_2025}
(Section~\ref{sec:scale_result}).

More importantly, paired analysis distinguishes two effects that
are conflated in aggregate accuracy. Expanding the input can
(i) recover targets that were not visible in the smaller input and
(ii) change how the model grounds targets that were already visible.
From Top-3 to Top-24, GPT and Gemini benefit from both effects.
From Top-6 to Top-24, however, their net
improvement arises from recovering previously unseen targets,
whereas every dense Qwen checkpoint exhibits a decrease in mean
final 3D accuracy on the same 235 queries whose targets were
already visible at Top-6, referred to as the `already-visible queries'. This contrasting, model-dependent
response is the central finding of our study.

For Qwen 4B, 8B, and 32B, the degradation on these already-visible queries is
primarily associated with less accurate 2D bounding-box localization rather than
a failure to select an image containing the target. Their localization is more reliable
when the selected image occupies one of the first three positions in the input
sequence, and relevance ordering, which places the most query-relevant views first,
mitigates the degradation. In contrast, GPT and Gemini show no comparable benefit
from relevance ordering.

Our contributions are fourfold:
\begin{itemize}
    \item \textbf{We show that view preselection can be an accuracy-relevant
    design choice, not merely a computational shortcut.} Under the same
    CLIP-ranked inputs and shared downstream pathway, the accuracy effect of
    preselection differs across grounding VLMs, motivating joint evaluation
    of the view budget and grounding VLM.

    \item \textbf{We introduce OTG, a grounding method and controlled evaluation
    protocol for this interaction.} OTG grounds each query with a single VLM
    call that selects one image and localizes the target in 2D, followed by a
    fixed 2D-to-3D instantiation pathway; only the observations supplied
    before VLM inference are varied. With this single call, OTG is competitive
    with prior zero-shot systems on ScanRefer-250.

    \item \textbf{We separate target recovery from changes in grounding for
    already-visible targets.}
    Paired-query analysis examines both effects by tracking
    image selection accuracy, direct 2D localization, and final 3D accuracy.
    We additionally report the Unique/Multiple class-multiplicity partition
    used by SeqVLM and Z3D as a descriptive diagnostic, while extending
    the evaluation through repeated runs, a second view selector for all six
    models, and field-of-view and shuffled-order controls.

    \item \textbf{We trace the performance degradation to less accurate bounding-box
    localization and demonstrate the importance of view ordering for smaller
    VLMs.}
    For Qwen 4B, 8B, and 32B, the performance degradation is primarily associated
    with reduced bounding-box localization accuracy, with localization
    being more reliable when the selected image occupies one of the first
    three positions in the input sequence.
    The three highest-ranked views under CLIP already contain the target
    in 90.0\% of queries, allowing relevance ordering to place
    target-relevant evidence in positions where localization is more reliable.
    These findings support the use of compact, relevance-ordered view sets
    for smaller VLMs.
\end{itemize}

\begin{figure*}[!t]
    \centering
    \includegraphics[width=\textwidth]{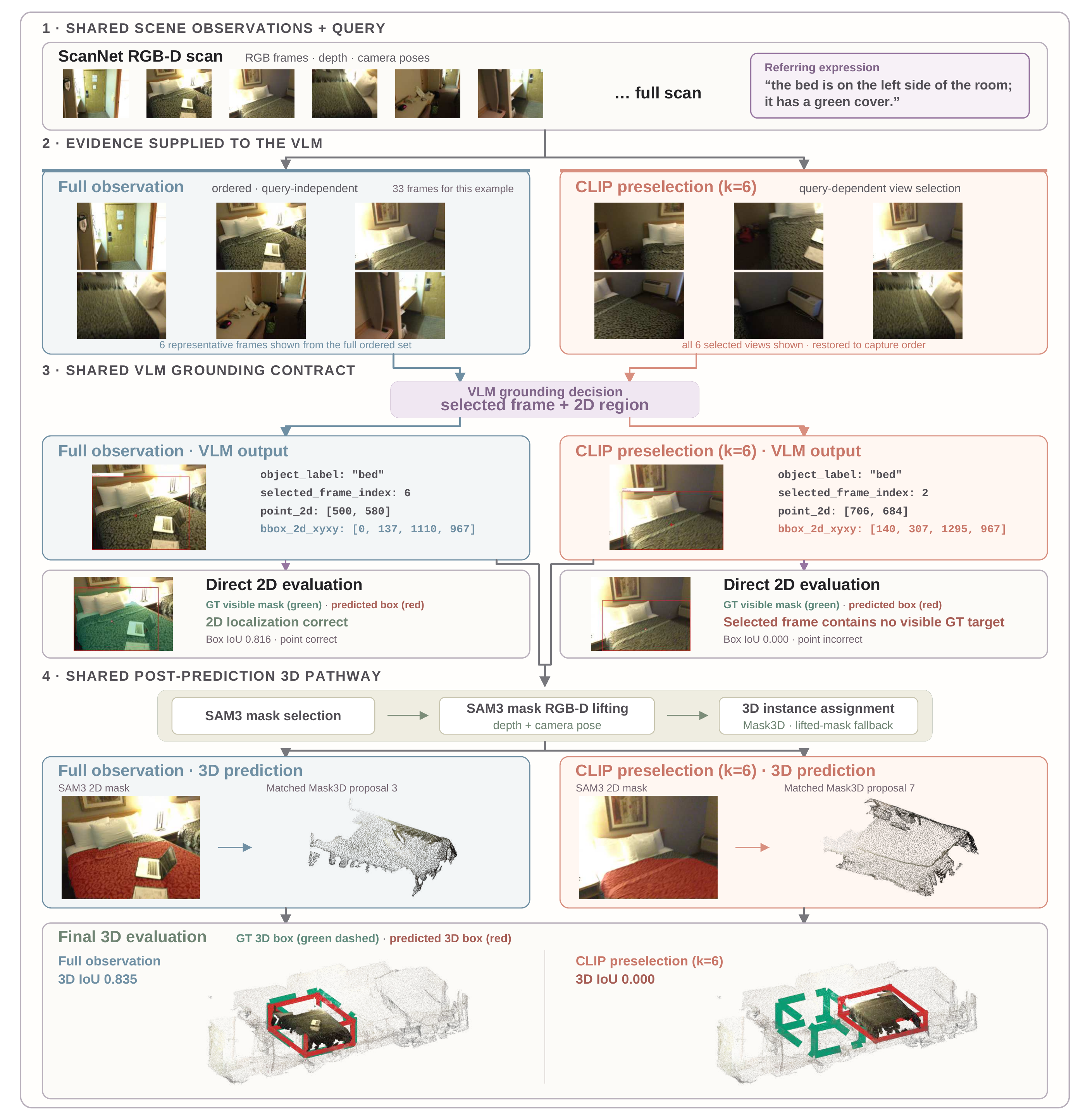}
    \caption{
    \textbf{Concrete OTG comparison using GPT-5.6.}
    Full observation and CLIP Top-$6$ differ only in the evidence supplied
    before VLM inference; they share the grounding contract and
    post-prediction 3D pathway. Box IoU is computed against the tight bounding
    rectangle of the GT mask.
    }
    \label{fig:otg_protocol}
\end{figure*}

\section{Related Work}

\paragraph{3D visual grounding and evidence construction.}
ScanRefer and ReferIt3D established language grounding in reconstructed indoor
scenes \citep{vedaldi_scanrefer_2020,vedaldi_referit3d_2020}. Supervised
methods learn correspondences between language and point clouds, object
proposals, or multimodal scene tokens
\citep{wu_eda_2023,zhu_3d-vista_2023,jain_unifying_2025}. Recent zero-shot
systems instead use general-purpose VLMs, but differ in how they construct
visual evidence before grounding. VLM-Grounder dynamically stitches image
sequences and aggregates multi-view projections
\citep{xu_vlm-grounder_2024};
SeqVLM filters proposals and constructs proposal-guided sequences
\citep{lin_seqvlm_2025}; SPAZER selects a holistic rendered view
\citep{jin_spazer_2025}; and SeeGround builds a query-conditioned rendered
interface \citep{li_seeground_2025}. These systems make the selection
and organization of visual evidence an integral part of the grounding pipeline.

ZSVG3D and CSVG instead perform grounding over 3D object proposals
\citep{yuan_visual_2024,yuan_solving_2025}. An LLM constructs a visual
program (ZSVG3D) or formulates a constraint-satisfaction problem (CSVG)
based on proposal attributes and spatial relationships. Neither approach
requires the LLM to select among image observations at the grounding
decision stage, so the number of views is not a direct consideration.
TAB, by contrast, employs an agentic approach involving multiple VLM
and tool calls over RGB-D frames \citep{wang_think_2026}.
OTG differs from these approaches by using a single VLM call to select
an image and localize the target in 2D, while systematically varying
the number of input views.

\paragraph{Spatial understanding from multi-view context.}
Recent studies evaluate spatial reasoning and multi-view understanding in
VLMs \citep{yang_thinking_2025,yeh_seeing_2025}. Complementary work develops
position-aware and spatially grounded video models, as well as hierarchical
scene representations \citep{zheng_video-3d_2025,yang_cambrian-s_2025,
yang_cambrian-p_2026,xu_tbhsu_2025}. We focus on which observations are made
available to the grounding model before it predicts the target.

\paragraph{View selection and evidence budgets.}
Z3D combines CLIP-based preselection with VLM view selection and reports
ablations on view usage and backbone choices \citep{drozdov_z3d_2026}.
SPAZER examines
candidate counts and rendered-view budgets \citep{jin_spazer_2025}, while
broader multimodal work develops retrieval, frame selection, and adaptive
evidence acquisition \citep{zou_air_2026,xu_rvlm_2026}. We focus on how the
accuracy effect of view preselection changes across grounding VLMs. Using
the same ranked observations and a shared downstream 3D pathway, we compare
each model's response to the same evidence expansion. Paired-query analysis
then separates recovery of omitted targets from grounding changes when the
target was already visible.

\section{Observe-Then-Ground}
\label{sec:otg}

\subsection{Task and controlled protocol}
Let a scene provide an RGB-D observation sequence
$\mathcal{O}=\{(I_t,D_t,P_t)\}_{t=1}^{T}$, where $I_t$ is an RGB frame, $D_t$
is its depth map, and $P_t$ is the camera pose. Given a referring expression
$q$, the goal is to predict a 3D axis-aligned bounding box $B^{3D}$ for the
referred object instance. For an evidence condition $\gamma$, the observation
interface constructs the RGB input
\begin{equation}
    \mathcal{I}_{\gamma}
    =
    g_{\gamma}\!\left(\{I_t\}_{t=1}^{T},q\right).
\end{equation}
Only $\mathcal{I}_{\gamma}$ is exposed to the VLM; depth and pose are reserved
for post-prediction 3D instantiation.

The VLM receives $q$ and $\mathcal{I}_{\gamma}$; each image is preceded by its
index, timestamp, and source-frame number (Appendix~\ref{app:prompt}). For each VLM, the grounding
prompt is fixed across view budgets. The shared output contract is
\begin{equation}
    y=(j,c,p,B^{2D}),
\end{equation}
where $j$ is the selected image index, $c$ is a concise object category, $p$ is
a 2D point, and $B^{2D}$ is a 2D bounding box in image $j$. Thus the VLM first
commits to an observation and a 2D region; it never receives depth, pose, point
clouds, or 3D proposals. Figure~\ref{fig:otg_protocol} illustrates this shared
contract. Across conditions, only the evidence interface changes.

\subsection{Evidence interfaces}

Every query starts from the same RGB candidate pool, sampled every 30 ScanNet
\citep{dai_scannet_2017}
frames. \emph{Full observation} refers to the complete stride-30
sampled pool in capture order, rather than the set of every original
ScanNet frame. For restricted conditions, CLIP ranks this same pool by
query--image similarity and retains up to $k\in\{3,6,12,24\}$ views.
Because all restricted conditions use the same frozen ranking,
the selected sets are nested. The retained frames are then restored
to capture order before VLM inference, which we refer to as
chronological ordering. In Section~\ref{sec:order_position}, we
additionally evaluate relevance ordering, in which the same selected
frames are presented in descending order of query--image similarity.

The budget $k$ controls the amount of view preselection: smaller $k$ removes
more frames, while larger $k$ gives the VLM more images from which to choose
and localize the target. The source pool, ranking, query, prompt, output schema,
and downstream pathway are
fixed across the dense Qwen sweep. GPT-5.6 and Gemini use the same Top-$k$
interfaces. Full is evaluated for Qwen3-VL-2B, Qwen3-VL-30B-A3B, GPT, and Gemini.

CLIP provides a fixed, reproducible ranking with direct precedent in zero-shot
3D grounding \citep{radford_learning_2021,drozdov_z3d_2026}. We use CLIP as the primary
selector to isolate how restriction interacts with the grounding VLM;
Section~\ref{sec:scale_result} repeats the sweep with SigLIP2.
Target-visible recall is computed from these frozen inputs before
VLM inference, so it depends on $k$ rather than the grounding VLM.

\subsection{Fixed 2D-to-3D instantiation}
After the VLM predicts $(j,c,p,B^{2D})$, category $c$ prompts SAM3
\citep{carion_sam_2025} on image $I_j$. We select the candidate mask with the
largest pixel-level IoU with $B^{2D}$; $p$ is retained for evaluation but does
not affect mask selection. If no category-prompted mask overlaps the box, the
box is used as an explicit SAM3 prompt. The selected mask is eroded, restricted
to its dominant valid-depth region, and back-projected using $D_j$, camera
intrinsics, and $P_j$.

The lifted points are voxelized and matched against Mask3D instance
proposals \citep{schult_mask3d_2023} generated from the reconstructed
scene point cloud using geometric voxel IoU. The proposal with the
highest overlap defines the final 3D prediction; if no proposal
overlaps, the lifted SAM3 mask serves as the fallback 3D candidate.
This pathway remains identical across evidence interfaces and models.
Appendix~\ref{app:implementation} provides implementation details,
while Appendix~\ref{app:prompt} contains the full prompts.
We evaluate the selected frame and predicted 2D region directly
before this pathway and report final 3D accuracy after
3D instance assignment.

\section{Experiments}
\label{sec:experiments}

\paragraph{Setup.}
Following VLM-Grounder \citep{xu_vlm-grounder_2024}, we use its 250-query
subset of ScanRefer, which we refer to as ScanRefer-250. The subset spans 115
scenes and contains 66 \emph{Unique} and 184 \emph{Multiple} queries, following
the partition used by SeqVLM and Z3D \citep{lin_seqvlm_2025,drozdov_z3d_2026}.
In this partition, Unique means
that the referred target is the only instance of its NYU40 semantic class in the
scene, whereas Multiple means that the scene contains at least one additional
instance of the same semantic class. This describes scene-level class multiplicity,
not linguistic or perceptual ambiguity. Full observation
contains 67.2 stride-30 frames per query on average. We report final 3D Acc@0.25/0.50, the percentage of queries whose predicted
axis-aligned 3D box has an intersection-over-union (IoU) of at least 0.25/0.50
with the ground-truth (GT) box; Appendix~\ref{app:evaluation} defines direct
2D, point, target-visible recall, and official aligned 3D metrics.

Our model $\times$ view-budget study evaluates all six VLMs at
Top-3/6/12/24. The dense within-family comparison includes Qwen3-VL Thinking
checkpoints at 2B, 4B, 8B, and 32B \citep{qwen3vl_technical_report_2025}.
A single CLIP ranking, computed with PE-Core-bigG-14-448
\citep{bolya_perception_encoder_2025}, is shared across all checkpoints.
GPT-5.6 and Gemini 3.8 Flash are evaluated across Top-3/6/12/24/Full.
Qwen3-VL-2B is additionally evaluated with Full, and Qwen3-VL-30B-A3B
provides an additional Top-6-versus-Full comparison.
Unless otherwise noted, results are reported as means $\pm$ sample
standard deviations across repeated runs
(Appendix~\ref{app:implementation}). We further evaluate all six models
using a second view selector, SigLIP2, and compare chronological and
relevance ordering at Top-6 and Top-24.
Across view budgets, the original images and
each model's per-image processing settings remain unchanged.
Appendices~\ref{app:implementation} and~\ref{app:prompt} provide details of the
checkpoints, prompts, processing and generation settings, and
downstream thresholds.

Direct 2D accuracy is the Acc@0.50 of the predicted 2D bounding box in the selected image.
Image selection accuracy measures whether the target is visible in the selected
image, whereas target-visible recall measures whether the target
appears in any image within the presented set. 
Queries for which the target is not visible in any input image
are retained in the accuracy calculations and scored as incorrect.

\subsection{Grounding performance against prior systems}

OTG achieves competitive zero-shot grounding performance. With
the open-weight Qwen3-VL-32B model and Top-6 inputs, OTG achieves
$56.0\pm0.7$
overall 3D Acc@0.50 on ScanRefer-250 under relevance ordering,
compared with $55.2\pm2.4$ under chronological ordering
(Tables~\ref{tab:scale_sweep} and~\ref{tab:rev_order250}), surpassing the 54.4 reported
for Z3D in Table~\ref{tab:prior}. With the more capable VLMs,
GPT-5.6 achieves $62.2\pm1.0$ at Top-12, while Gemini achieves
$61.8\pm0.5$ at Top-24, representing the highest overall Acc@0.50
among the zero-shot methods compared in Table~\ref{tab:prior}.
These cross-system comparisons provide context; the conclusions regarding
view budgets come from controlled within-model comparisons.

\begin{table*}[!ht]
\centering

\caption{ScanRefer 3D grounding results. Supervised methods report their
original results on the full validation set, while
zero-shot methods are evaluated on ScanRefer-250.
OTG uses Top-6 views with relevance ordering for Qwen3-VL-32B,
Top-12 for GPT-5.6, and Top-24 for Gemini, with chronological
ordering for the latter two. OTG results are reported as
means $\pm$ sample standard deviations across repeated runs.
All values are percentages; ``--'' indicates an unreported metric.}

\label{tab:prior}
\setlength{\tabcolsep}{3pt}\small
\resizebox{\ifdim\width>\linewidth\linewidth\else\width\fi}{!}{\begin{tabular}{@{}lrrrrrr@{}}
\toprule
& \multicolumn{2}{c}{Unique} & \multicolumn{2}{c}{Multiple} & \multicolumn{2}{c}{Overall} \\
\cmidrule(lr){2-3}\cmidrule(lr){4-5}\cmidrule(lr){6-7}
Method & @0.25 & @0.50 & @0.25 & @0.50 & @0.25 & @0.50 \\
\midrule
\multicolumn{7}{@{}l}{\textit{Supervised}} \\
ScanRefer \citep{vedaldi_scanrefer_2020} & 67.6 & 46.2 & 32.1 & 21.3 & 39.0 & 26.1 \\
EDA \citep{wu_eda_2023} & 85.8 & 68.6 & 49.1 & 37.6 & 54.6 & 42.3 \\
3D-VisTA \citep{zhu_3d-vista_2023} & 81.6 & 75.1 & 43.7 & 39.1 & 50.6 & 45.8 \\
UniVLG \citep{jain_unifying_2025} & -- & -- & -- & -- & 63.5 & 56.4 \\
\midrule
\multicolumn{7}{@{}l}{\textit{Zero-shot; ScanRefer-250}} \\
VLM-Grounder \citep{xu_vlm-grounder_2024} & 66.0 & 29.8 & 48.3 & 33.5 & 51.6 & 32.8 \\
SeqVLM \citep{lin_seqvlm_2025} & 77.3 & 72.7 & 47.8 & 41.3 & 55.6 & 49.6 \\
SPAZER \citep{jin_spazer_2025} & 80.9 & 72.3 & 51.7 & 43.4 & 57.2 & 48.8 \\
Z3D \citep{drozdov_z3d_2026} & 87.9 & 81.8 & 51.7 & 44.6 & 61.2 & 54.4 \\
MCM-VG \citep{yin_multiple_2026} & 81.8 & 74.2 & 54.9 & 46.2 & 62.0 & 53.6 \\
\midrule
OTG, Qwen3-VL-32B & \stat{85.9}{0.9} & \stat{80.8}{0.9} & \stat{52.2}{1.4} & \stat{47.1}{1.3} & \stat{61.1}{0.9} & \stat{56.0}{0.7} \\
OTG, GPT-5.6 & \stat{90.3}{0.8} & \stat{83.0}{0.7} & \stat{61.7}{1.7} & \stat{54.8}{1.2} & \stat{69.3}{1.4} & \stat{62.2}{1.0} \\
OTG, Gemini & \stat{86.1}{0.7} & \stat{80.0}{0.7} & \stat{61.8}{0.9} & \stat{55.3}{0.9} & \stat{68.2}{0.5} & \stat{61.8}{0.5} \\
\bottomrule
\end{tabular}}
\end{table*}

\subsection{View-budget responses across VLMs and query regimes}
\label{sec:scale_result}

\begin{figure*}[!ht]
\centering
\includegraphics[width=0.85\textwidth]{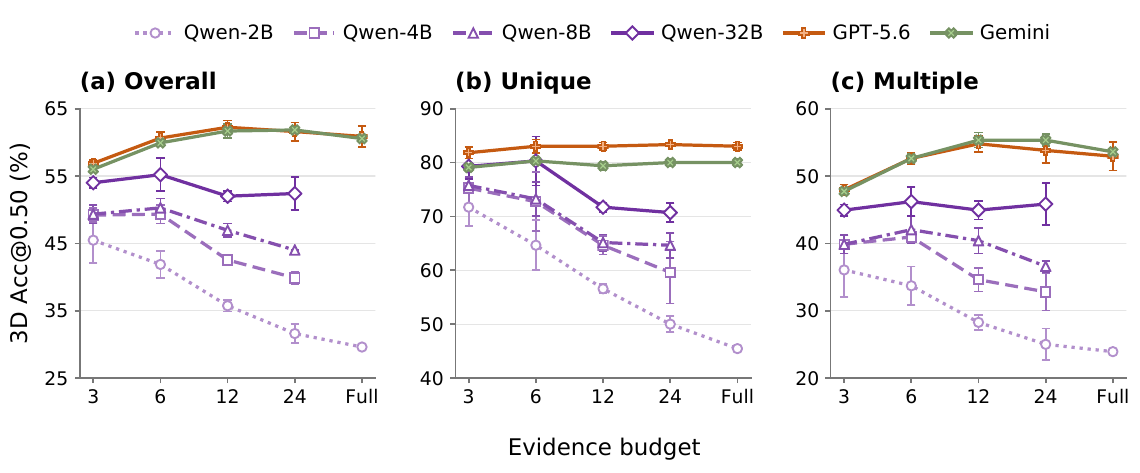}
\caption{\textbf{View-budget responses across VLMs and scene-level
class multiplicity.}
Final 3D Acc@0.50 is reported for (a) all 250 queries,
(b) 66 Unique queries, and (c) 184 Multiple queries.
Values on the horizontal axis indicate CLIP Top-$k$ view
budgets; Full denotes the complete stride-30 sampled pool.
Points represent mean accuracy across repeated runs, with error
bars indicating the sample standard deviation; the Qwen-2B Full
condition is based on a single run.
Panels use different vertical axis ranges for readability.}
\label{fig:scale_curves}
\end{figure*}

\begin{table}[htbp]
\centering
\caption{Model \(\times\) budget 3D bbox Acc@0.50 (\%) with the CLIP and SigLIP2 view selectors.}\label{tab:scale_sweep}\label{tab:full_endpoints}\label{tab:selector}
\small\setlength{\tabcolsep}{4pt}
\resizebox{\ifdim\width>\linewidth\linewidth\else\width\fi}{!}{\begin{tabular}{@{}lrrrrrr@{}}
\toprule
Model & Top-3 & Top-6 & Top-12 & Top-24 & Full & \shortstack{Top-24 minus\\Top-6 (pp)} \\
\midrule
\multicolumn{7}{@{}l}{\textit{CLIP view selector}} \\
Qwen3-VL-2B & \stat{45.5}{3.4} & \stat{41.9}{2.0} & \stat{35.7}{0.8} & \stat{31.6}{1.4} & \(29.6^{\dagger}\) & \stat{-10.3}{3.3} \\
Qwen3-VL-4B & \stat{49.2}{1.1} & \stat{49.3}{1.4} & \stat{42.5}{0.8} & \stat{39.9}{0.9} & \textemdash & \stat{-9.5}{0.8} \\
Qwen3-VL-8B & \stat{49.3}{1.4} & \stat{50.3}{1.4} & \stat{46.9}{1.0} & \stat{44.0}{0.0} & \textemdash & \stat{-6.3}{1.4} \\
Qwen3-VL-32B & \stat{54.0}{0.8} & \stat{55.2}{2.4} & \stat{52.0}{0.8} & \stat{52.4}{2.4} & \textemdash & \stat{-2.8}{4.0} \\
GPT-5.6 & \stat{56.9}{0.5} & \stat{60.6}{0.9} & \stat{62.2}{1.0} & \stat{61.6}{1.4} & \stat{60.9}{1.6} & \stat{+1.0}{1.9} \\
Gemini 3.8 Flash & \stat{56.0}{0.3} & \stat{59.9}{0.5} & \stat{61.7}{1.0} & \stat{61.8}{0.5} & \stat{60.6}{0.5} & \stat{+1.9}{0.7} \\
Qwen3-VL-30B-A3B (MoE) & \textemdash & \(50.0^{\dagger}\) & \textemdash & \textemdash & \(40.4^{\dagger}\) & \textemdash \\
\midrule
\multicolumn{7}{@{}l}{\textit{SigLIP2 view selector}} \\
Qwen3-VL-2B & \(42.8\) & \(42.0\) & \(37.2\) & \(28.0\) & \textemdash & \(-14.0\) \\
Qwen3-VL-4B & \(48.4\) & \(50.0\) & \(44.4\) & \(41.2\) & \textemdash & \(-8.8\) \\
Qwen3-VL-8B & \(49.6\) & \(49.2\) & \(48.0\) & \(40.8\) & \textemdash & \(-8.4\) \\
Qwen3-VL-32B & \(54.0\) & \(54.8\) & \(52.4\) & \(50.4\) & \textemdash & \(-4.4\) \\
GPT-5.6 & \(56.0\) & \(58.8\) & \(60.0\) & \(60.0\) & \textemdash & \(+1.2\) \\
Gemini 3.8 Flash & \(57.2\) & \(60.8\) & \(62.0\) & \(62.0\) & \textemdash & \(+1.2\) \\
\bottomrule
\end{tabular}}
\tabnote{CLIP: mean \(\pm\) sample SD over three runs (Qwen) or five runs (GPT, Gemini); SigLIP2: one run per condition. Views are in chronological order. pp: percentage points; differences are computed within each run. \(\dagger\): single run. A dash marks a condition that was not run.}
\end{table}

\paragraph{Overall response.}
The same expansion of visual evidence reduces accuracy
for Qwen beyond its best-performing compact view budgets,
whereas GPT and Gemini improve up to Top-12, with
performance remaining broadly stable at Top-24
(Figure~\ref{fig:scale_curves}(a), Table~\ref{tab:scale_sweep}).
Within Qwen, the highest mean final 3D accuracy occurs at
Top-3 for 2B and at Top-6 for 8B and 32B, while 4B achieves
comparable accuracy at both budgets.
From Top-6 to Top-24, mean final 3D accuracy decreases by
10.3/9.5/6.3/2.8 percentage points for Qwen 2B/4B/8B/32B,
respectively. The decreases are observed in every run for Qwen 2B,
4B, and 8B, whereas Qwen 32B exhibits a decrease on average,
with one run showing an improvement.

GPT-5.6 instead improves from 56.9 at Top-3 to 62.2 at Top-12; its mean
accuracies at Top-12, Top-24, and Full are comparable relative to the observed
run-to-run variation. Gemini similarly improves from 56.0 at Top-3
to 61.8 at Top-24, before decreasing to 60.6 with Full in all five runs.
These contrasting responses persist across repeated runs,
providing evidence of systematic differences between the two groups
of VLMs, rather than artifacts of a single experimental run.

\paragraph{View selector.}
To investigate whether the observed trends depend on the view selection
method, we evaluate two selectors, CLIP (PE-Core ranking) and SigLIP2
\citep{tschannen_siglip2_2025}, across all six VLMs at Top-3/6/12/24
view budgets (Table~\ref{tab:scale_sweep}). Under both selectors,
increasing the view budget from Top-6 to Top-24 reduces accuracy for
all four Qwen models. In contrast, GPT and Gemini improve from Top-6
to Top-12, with performance remaining broadly stable at Top-24.
The consistency of these contrasting trends across both selectors
suggests that the response to increasing view budgets depends
primarily on the grounding VLM, rather than on the particular
view selection method.

\paragraph{Unique and Multiple.}

Figure~\ref{fig:scale_curves}(b,c) shows that the improvements of GPT and Gemini
are concentrated on Multiple queries, while their accuracy on Unique queries
remains nearly constant across view budgets (Appendix~\ref{app:complete}). All 15 targets not visible at
Top-6 belong to Multiple queries. Beyond Top-6, accuracy decreases on Unique
queries for all four Qwen models and on Multiple queries for Qwen 2B, 4B, and 8B.

\subsection{What changes when more views are provided?}
\label{sec:query_changes}

Target coverage alone cannot explain these contrasting responses:
target-visible recall increases from 90.0\% at Top-3 to
94.0\%, 98.4\%, and 100.0\% at Top-6/12/24, respectively,
yet Top-24 does not achieve the highest accuracy for any of the
Qwen models. Adding views can recover previously unseen
targets, but may also alter grounding accuracy for targets that
were already visible. We distinguish these cases using the
official visible-instance annotations (gain and loss counts in Appendix~\ref{app:paired}).

\subsubsection{Additional views recover unseen targets but harm already-visible ones}
\label{sec:recovered_visible}

\begin{table}[htbp]
\centering

\caption{
Accuracy changes from Top-6 to Top-24 by target visibility.
The last three columns give the overall 3D change
and its contributions from already-visible and newly visible targets.
}
\label{tab:target_present}

\footnotesize
\setlength{\tabcolsep}{5pt}
\renewcommand{\arraystretch}{1.0}

\resizebox{\ifdim\tabscale\width>\linewidth\linewidth\else\tabscale\width\fi}{!}{%
\begin{tabular}{@{}lrrrrrr@{}}
\toprule
& \multicolumn{2}{c}{Visible at Top-6 (235)}
& \multicolumn{1}{c}{Newly visible (15)}
& \multicolumn{3}{c}{All queries (250)} \\
\cmidrule(lr){2-3}
\cmidrule(lr){4-4}
\cmidrule(l){5-7}

Model
& \shortstack{2D Acc.\\$\Delta$ (pp)}
& \shortstack{3D Acc.\\$\Delta$ (pp)}
& \shortstack{3D Acc.\\at Top-24 (\%)}
& \shortstack{3D Acc.\\$\Delta$ (pp)}
& \shortstack{Already-visible\\contribution (pp)}
& \shortstack{Newly visible\\contribution (pp)} \\
\midrule
Qwen3-VL-2B & \stat{-7.2}{0.9} & \stat{-11.1}{3.4} & \stat{2.2}{3.8} & \stat{-10.3}{3.3} & \stat{-10.4}{3.2} & \stat{+0.1}{0.2} \\
Qwen3-VL-4B & \stat{-15.0}{0.9} & \stat{-10.5}{0.9} & \stat{6.7}{0.0} & \stat{-9.5}{0.8} & \stat{-9.9}{0.8} & \stat{+0.4}{0.0} \\
Qwen3-VL-8B & \stat{-11.5}{0.4} & \stat{-7.5}{1.5} & \stat{13.3}{0.0} & \stat{-6.3}{1.4} & \stat{-7.1}{1.4} & \stat{+0.8}{0.0} \\
Qwen3-VL-32B & \stat{-17.9}{4.5} & \stat{-3.7}{4.0} & \stat{11.1}{3.8} & \stat{-2.8}{4.0} & \stat{-3.5}{3.8} & \stat{+0.7}{0.2} \\
\addlinespace[2pt]
GPT-5.6 & \stat{-0.9}{2.7} & \stat{-0.8}{2.1} & \stat{28.0}{5.6} & \stat{+1.0}{1.9} & \stat{-0.7}{1.9} & \stat{+1.7}{0.3} \\
Gemini 3.8 Flash & \stat{+0.9}{1.3} & \stat{-0.4}{0.9} & \stat{38.7}{3.0} & \stat{+1.9}{0.7} & \stat{-0.4}{0.8} & \stat{+2.3}{0.2} \\
\bottomrule
\end{tabular}%
}

\tabnote{
Accuracy is Acc@0.50; $\Delta$ is Top-24 minus Top-6.
Newly visible targets are not visible at Top-6, so their
Top-6 accuracy is zero. The two contributions sum to the overall change
before rounding. Runs as in Table~\ref{tab:scale_sweep}.
}
\end{table}

\paragraph{Qwen models.}
From Top-6 to Top-24, all four Qwen models exhibit a decrease in
accuracy on the same 235 queries whose targets are already visible
at Top-6. Final 3D accuracy decreases by 11.1/10.5/7.5/3.7
percentage points for Qwen 2B/4B/8B/32B, respectively, with the
decrease observed in every run except one for Qwen 32B
(Table~\ref{tab:target_present}).
The corresponding losses in overall accuracy attributable to
already-visible targets are 10.4/9.9/7.1/3.5 percentage points,
substantially outweighing the gains of 0.1--0.8 percentage points
from recovering previously unseen targets.
Table~\ref{tab:paired_means} summarizes the mean numbers of
gains and losses across all six models, while
Figures~\ref{fig:budget_monitor}--\ref{fig:budget_chair}
provide illustrative examples of predictions.

\paragraph{GPT-5.6 and Gemini.}
In contrast, GPT and Gemini maintain broadly stable accuracy on
already-visible targets as the view budget increases from Top-6
to Top-24. The corresponding losses in overall accuracy are only
0.7 and 0.4 percentage points, respectively
(Table~\ref{tab:target_present}).
Among the 15 queries whose targets are visible at Top-24 but not at Top-6,
GPT and Gemini successfully ground 28.0\% and 38.7\%, respectively,
compared with at most 13.3\% for the Qwen models. These recoveries
contribute 1.7 and 2.3 percentage points to overall accuracy,
respectively, more than compensating for the small losses on
already-visible targets. Over the broader expansion from Top-3
to Top-24, both models also improve their grounding accuracy
on targets already visible at Top-3 (Table~\ref{tab:paired_means}).

Together, these findings demonstrate that the performance degradation
observed in smaller VLMs cannot be explained by insufficient target
coverage. Rather, it is primarily attributable to reduced grounding accuracy
on targets that were already visible. More generally, increasing
the view budget becomes detrimental when the loss of accuracy
on already-visible targets outweighs the benefits of recovering
previously unseen targets.

\subsubsection{Image selection or 2D localization?}
\label{sec:selection_box}

To investigate why Qwen models lose accuracy as the view budget increases,
we distinguish between selecting an image containing the target and
accurately localizing the target within that image. We focus on the 235
queries whose targets are already visible at Top-6
(Table~\ref{tab:rev_stage235}). From Top-6 to Top-24, image selection
accuracy decreases by only 4.1/3.1/1.0 percentage points for Qwen
4B/8B/32B, respectively, while direct 2D accuracy drops by
15.0/11.5/17.9 points. This indicates that the degradation is primarily
associated with less accurate bounding-box localization rather than
failure to select a target-containing image
(Figure~\ref{fig:iou_hist}). Qwen 2B also shows a substantial decline
in image selection accuracy. In contrast, neither GPT nor Gemini
exhibits comparable degradation at either stage. These differences
are already present in the VLM's direct 2D predictions, before the fixed
downstream pathway. Invalid outputs are too rare to explain the decline
(0--1.2\% of queries per run; Table~\ref{tab:rev_invalid}).

The degradation persists even without same-class distractors. On the
66 Unique queries, where the target is the only object of its class
in the scene, final 3D accuracy decreases by 14.6/13.1/8.6/9.6
percentage points for Qwen 2B/4B/8B/32B, respectively
(Table~\ref{tab:rev_stage66}). These losses are at least as large
as those observed across the 235 already-visible queries, indicating
that confusion between same-class objects alone cannot explain
the degradation.

\begin{table}[htbp]
\centering

\caption{
Image selection, 2D, and 3D accuracy at Top-6 and Top-24 under the two presentation
orders, on the 235 queries whose targets are already visible at Top-6.
}
\label{tab:rev_stage235}

\footnotesize
\setlength{\tabcolsep}{3pt}
\renewcommand{\arraystretch}{1.0}

\resizebox{\ifdim\tabscale\width>\linewidth\linewidth\else\tabscale\width\fi}{!}{%
\begin{tabular}{@{}llrrrrrrrrr@{}}
\toprule
& & \multicolumn{3}{c}{Image selection Acc.}
  & \multicolumn{3}{c}{2D Acc@0.50}
  & \multicolumn{3}{c}{3D Acc@0.50} \\
\cmidrule(lr){3-5}
\cmidrule(lr){6-8}
\cmidrule(l){9-11}

Model & Order
& Top-6 & Top-24 & $\Delta$
& Top-6 & Top-24 & $\Delta$
& Top-6 & Top-24 & $\Delta$ \\
& & (\%) & (\%) & (pp)
  & (\%) & (\%) & (pp)
  & (\%) & (\%) & (pp) \\
\midrule
Qwen3-VL-2B & Chronological & \(80.1\) & \(66.7\) & \stat{-13.5}{2.1} & \(15.5\) & \(8.2\) & \stat{-7.2}{0.9} & \(44.5\) & \(33.5\) & \stat{-11.1}{3.4} \\
 & Relevance & \(80.6\) & \(77.3\) & \stat{-3.3}{5.7} & \(15.0\) & \(14.6\) & \stat{-0.4}{2.1} & \(46.5\) & \(42.0\) & \stat{-4.5}{5.6} \\
\addlinespace[2pt]
Qwen3-VL-4B & Chronological & \(84.0\) & \(79.9\) & \stat{-4.1}{2.1} & \(24.7\) & \(9.6\) & \stat{-15.0}{0.9} & \(52.5\) & \(42.0\) & \stat{-10.5}{0.9} \\
 & Relevance & \(84.3\) & \(81.7\) & \stat{-2.6}{1.5} & \(27.0\) & \(20.3\) & \stat{-6.7}{5.8} & \(52.1\) & \(47.8\) & \stat{-4.3}{1.9} \\
\addlinespace[2pt]
Qwen3-VL-8B & Chronological & \(86.2\) & \(83.1\) & \stat{-3.1}{0.5} & \(26.0\) & \(14.5\) & \stat{-11.5}{0.4} & \(53.5\) & \(46.0\) & \stat{-7.5}{1.5} \\
 & Relevance & \(84.8\) & \(85.5\) & \stat{+0.7}{1.9} & \(26.2\) & \(22.0\) & \stat{-4.3}{2.0} & \(51.8\) & \(48.7\) & \stat{-3.1}{3.0} \\
\addlinespace[2pt]
Qwen3-VL-32B & Chronological & \(86.8\) & \(85.8\) & \stat{-1.0}{2.6} & \(52.1\) & \(34.2\) & \stat{-17.9}{4.5} & \(58.7\) & \(55.0\) & \stat{-3.7}{4.0} \\
 & Relevance & \(85.7\) & \(87.2\) & \stat{+1.6}{2.9} & \(52.1\) & \(48.1\) & \stat{-4.0}{1.0} & \(59.6\) & \(57.0\) & \stat{-2.6}{1.5} \\
\midrule
\addlinespace[2pt]
GPT-5.6 & Chronological & \(86.9\) & \(86.2\) & \stat{-0.7}{1.1} & \(70.6\) & \(69.8\) & \stat{-0.9}{2.7} & \(64.5\) & \(63.7\) & \stat{-0.8}{2.1} \\
 & Relevance & \(86.0\) & \(85.5\) & \(-0.4\) & \(68.5\) & \(69.4\) & \(+0.9\) & \(62.1\) & \(60.9\) & \(-1.3\) \\
\addlinespace[2pt]
Gemini 3.8 Flash & Chronological & \(86.5\) & \(88.6\) & \stat{+2.1}{0.9} & \(71.2\) & \(72.1\) & \stat{+0.9}{1.3} & \(63.7\) & \(63.3\) & \stat{-0.4}{0.9} \\
 & Relevance & \(88.1\) & \(89.4\) & \(+1.3\) & \(73.2\) & \(73.6\) & \(+0.4\) & \(64.7\) & \(64.3\) & \(-0.4\) \\
\bottomrule
\end{tabular}%
}

\tabnote{
Image selection accuracy: the VLM-selected image contains the target.
$\Delta$ is Top-24 minus Top-6, given with $\pm$ sample SD.
Chronological order: three runs (Qwen) or five runs (GPT, Gemini). Relevance order: three runs (Qwen) or one run (GPT, Gemini).
Table~\ref{tab:rev_stage235_full} gives the standard deviations of the Top-6 and Top-24 values.
}
\end{table}

However, changes in direct 2D accuracy do not necessarily translate
into equivalent changes in final 3D accuracy. For Qwen 32B, direct
2D accuracy decreases by 17.9 percentage points from Top-6 to Top-24, while
final 3D accuracy drops by only 3.7 points. This difference reflects
the intervening segmentation and instance assignment stages
(Figure~\ref{fig:qwen32b_2d3d_chair}), through which a 2D bounding
box that only partially overlaps the target can still produce
the correct 3D instance
(Figures~\ref{fig:poor_overlap_3d} and~\ref{fig:qwen_small_2d3d}).

\subsection{When are 2D bounding boxes less accurate?}
\label{sec:order_position}

We examine this question on the same 235 queries by comparing two
presentation orders of the same views: chronological ordering, which
follows the scan sequence, and relevance ordering, which ranks images
by CLIP image--text similarity. The two conditions contain the same
views, keeping visual content and sequence length unchanged. Under
relevance ordering, the original Top-6 views remain in the first six
positions, with additional views appended as the budget increases.

For all four Qwen models, bounding-box localization is more accurate when
the VLM-selected image appears among the first three input positions than
when it appears later (Table~\ref{tab:rev_position_box}). At Top-24, the
accuracy difference between early and later selections ranges from 12 to
30 percentage points for Qwen, compared with less than 8 points for GPT
and Gemini. Under chronological ordering, the selected image appears
among these positions in only 18--28\% of cases for Qwen at Top-24,
compared with 54--76\% under relevance ordering.

\begin{table}[htbp]
\centering

\caption{
2D localization accuracy by the position of the selected image, under
chronological and relevance ordering. Results are on
the 235 queries whose targets are visible at Top-6.
}
\label{tab:rev_position_box}

\footnotesize
\setlength{\tabcolsep}{3pt}
\renewcommand{\arraystretch}{1.0}

\resizebox{\ifdim\tabscale\width>\linewidth\linewidth\else\tabscale\width\fi}{!}{%
\begin{tabular}{@{}llrrrrrrrr@{}}
\toprule
& & \multicolumn{4}{c}{Top-6}
  & \multicolumn{4}{c}{Top-24} \\
\cmidrule(lr){3-6}
\cmidrule(l){7-10}

& & \multicolumn{2}{c}{Early (1--3)}
  & \multicolumn{2}{c}{Later (4--6)}
  & \multicolumn{2}{c}{Early (1--3)}
  & \multicolumn{2}{c}{Later (4--24)} \\
\cmidrule(lr){3-4}
\cmidrule(lr){5-6}
\cmidrule(lr){7-8}
\cmidrule(l){9-10}

Model & Order
& Acc. (\%) & Share (\%)
& Acc. (\%) & Share (\%)
& Acc. (\%) & Share (\%)
& Acc. (\%) & Share (\%) \\
\midrule
Qwen3-VL-2B & Chronological & \stat{25.4}{2.7} & 62 & \stat{9.3}{5.6} & 38 & \stat{21.3}{6.7} & 25 & \stat{9.3}{1.2} & 75 \\
 & Relevance & \stat{21.1}{3.8} & 79 & \stat{9.9}{4.1} & 21 & \stat{24.2}{3.2} & 76 & \stat{2.3}{0.2} & 24 \\
\addlinespace[2pt]
Qwen3-VL-4B & Chronological & \stat{34.6}{3.6} & 61 & \stat{21.7}{4.2} & 39 & \stat{28.6}{3.7} & 28 & \stat{5.6}{1.3} & 72 \\
 & Relevance & \stat{35.7}{3.0} & 67 & \stat{24.4}{3.4} & 33 & \stat{31.5}{6.8} & 65 & \stat{12.4}{2.5} & 35 \\
\addlinespace[2pt]
Qwen3-VL-8B & Chronological & \stat{38.1}{1.8} & 55 & \stat{20.3}{3.8} & 45 & \stat{32.4}{6.9} & 26 & \stat{12.1}{2.7} & 74 \\
 & Relevance & \stat{34.6}{1.5} & 65 & \stat{24.1}{1.9} & 35 & \stat{33.6}{4.3} & 60 & \stat{14.1}{2.7} & 40 \\
\addlinespace[2pt]
Qwen3-VL-32B & Chronological & \stat{65.9}{3.9} & 47 & \stat{54.7}{2.6} & 53 & \stat{64.1}{3.0} & 18 & \stat{34.5}{2.6} & 82 \\
 & Relevance & \stat{63.1}{4.5} & 61 & \stat{57.2}{1.0} & 39 & \stat{68.5}{4.7} & 54 & \stat{39.1}{5.5} & 46 \\
\addlinespace[2pt]
\midrule
\addlinespace[2pt]
GPT-5.6 & Chronological & \stat{80.7}{2.0} & 55 & \stat{82.0}{2.9} & 45 & \stat{87.2}{6.9} & 15 & \stat{79.9}{1.8} & 85 \\
 & Relevance & \(81.6\) & 67 & \(75.8\) & 33 & \(83.6\) & 55 & \(78.0\) & 45 \\
\addlinespace[2pt]
Gemini 3.8 Flash & Chronological & \stat{82.2}{1.4} & 63 & \stat{82.8}{0.9} & 37 & \stat{80.9}{2.2} & 22 & \stat{81.5}{1.5} & 78 \\
 & Relevance & \(81.4\) & 75 & \(88.2\) & 25 & \(81.8\) & 63 & \(83.3\) & 37 \\
\bottomrule
\end{tabular}%
}

\tabnote{
Only queries whose VLM-selected image contains the target are counted.
Early and Later: position of the selected image in the input.
Acc.: 2D bounding-box Acc@0.50 within a position group;
Share: percentage of these selections in it.
Chronological order: three runs (Qwen) or five runs (GPT, Gemini). Relevance order: three runs (Qwen) or one run (GPT, Gemini).
}
\end{table}

At Top-6, presentation order has little effect on the mean 2D and 3D
accuracy of the Qwen models. However, relevance ordering substantially
reduces the degradation in direct 2D accuracy as the budget increases to
Top-24.
For Qwen 2B/4B/8B/32B, the decreases in direct 2D accuracy are
7.2/15.0/11.5/17.9 percentage points under chronological ordering,
compared with only 0.4/6.7/4.3/4.0 points under relevance ordering.
The corresponding decreases in final 3D accuracy are reduced from
11.1/10.5/7.5/3.7 to 4.5/4.3/3.1/2.6 points
(Table~\ref{tab:rev_stage235}). In contrast, GPT and Gemini show
no comparable improvement in the available relevance-ordering runs:
at Top-24, their direct 2D accuracy changes by only $-0.4$ and
$+1.5$ points, respectively, relative to chronological ordering.
The remaining degradation under relevance ordering cannot be
attributed to a single mechanism, as increased sequence length
and additional visual content remain confounded.

These results suggest that smaller VLMs benefit from having
target-relevant views presented early in the input sequence,
where their localization is more reliable. CLIP-based relevance
ordering provides a simple way to achieve this, as its three
highest-ranked views already contain the target for 90.0\% of
queries. Overall, the findings support compact, relevance-ordered
view sets for smaller VLMs, while GPT and Gemini exhibit greater
robustness to additional views and no comparable benefit from
relevance ordering.

\subsection{Broader evidence and efficiency}
\label{sec:gpt_curve}

\textbf{Efficiency.} For GPT and Gemini, Top-24 achieves comparable or higher accuracy
than Full (Section~\ref{sec:scale_result}) while using substantially fewer
images: on average, Top-24 contains 23.8 images, compared with 67.2 for Full,
a reduction of 64.6\%, while retaining complete target visibility.
Conversely, the compact Top-6 setting outperforms Full for
Qwen3-VL-2B and Qwen3-VL-30B-A3B
(Table~\ref{tab:full_endpoints}), further indicating that
the value of view preselection depends on the grounding VLM.
\textbf{Field of view.} For GPT, center-50 cropping, which halves the visible image area,
lowers 3D Acc@0.50 to 58.0 for Full and 56.4 for Top-6,
2.9 and 4.2 percentage points below the respective five-run means.
Appendix~\ref{app:stress} provides further details, including a shuffled-order control.

\section{Conclusion}

We introduced OTG to investigate how view preselection influences zero-shot
3D grounding under a fixed grounding interface and downstream pathway.
Increasing the number of views from the same CLIP-ranked set reveals contrasting
model-dependent responses: dense Qwen checkpoints exhibit declining accuracy beyond
compact view budgets, whereas GPT and Gemini improve up to Top-12 and remain broadly
stable at Top-24. Our paired analysis distinguishes the benefits of recovering
previously unseen targets from changes in grounding accuracy for targets that were
already visible. For Qwen 4B, 8B, and 32B, the degradation is primarily associated
with less accurate bounding-box localization. Their localization is more reliable when the
selected image occupies one of the first three positions in the input sequence, and
relevance ordering, which places the most query-relevant views first, mitigates the
degradation. These findings highlight the benefits of compact, relevance-ordered inputs
for smaller VLMs and show that the effectiveness of view preselection depends
on the grounding VLM. We recommend evaluating view budgets and presentation orders
for each grounding VLM.

\section*{Reproducibility Statement}
Sections~\ref{sec:otg} and~\ref{sec:experiments} specify the evidence
interfaces, query subset, model comparisons, and evaluation protocol. Appendices
\ref{app:evaluation}--\ref{app:additional} provide the exact checkpoints,
downstream settings, prompt, detailed metrics, and diagnostic definitions.
The main results are means over three runs per condition for the Qwen models
and five for GPT and Gemini. The
released pipeline records the ranked and presented frames, target visibility,
VLM prediction, and final 3D output needed to reproduce each evaluation and
the paired-query counts. Code
and reproduction materials are available at
\url{https://github.com/WentingXu3o3/otg}.

\section*{Ethics Statement}
We use the established ScanNet and ScanRefer benchmarks and collect no new
human-subject data. Our evaluation inherits the privacy, geographic, and
representational limitations of these datasets; released artifacts will follow
their original licenses and access conditions.

\section*{AI Use Statement}
The authors conceived the research question, designed the experiments,
interpreted the results, and determined all claims and conclusions. Under author
direction, generative AI assistants supported hypothesis and method refinement,
code implementation and editing, experiment orchestration, literature and
result summarization, figure preparation, and manuscript drafting and editing.
The authors reviewed all AI-assisted outputs, verified experimental settings and
executions, numerical results, citations, and claims, and take full
responsibility for the paper.

\clearpage
\bibliography{vid3dg}
\bibliographystyle{iclr2027_conference}

\appendix
\raggedbottom

\section{Detailed Evaluation Definitions}
\label{app:evaluation}

\paragraph{Visible 2D ground truth.}
The official ScanNet filtered 2D instance map provides a pixel mask for each
visible object instance in a frame. We convert the target mask to its tight
enclosing rectangle for box IoU and test point accuracy directly against its
pixels; the mask itself is not supplied to the VLM. Frames in which the target
has no annotated visible pixel cannot produce a correct direct 2D localization.

\paragraph{Official aligned 3D coordinates.}
The points of the predicted instance (the assigned Mask3D proposal, or the
lifted SAM3 points in the fallback case) and the ScanRefer ground-truth
instance points are expressed in the official axis-aligned scene frame.
Axis-aligned boxes are reconstructed and compared using volumetric IoU. Queries
with IoU greater than or equal to the threshold count as correct.

\paragraph{Target-visible recall.}
Target-visible recall is measured before VLM inference. A query is recalled if at least
one presented frame contains pixels of the ground-truth target in the official
2D annotation. Failed-recall queries remain in the accuracy denominator because
removing them would hide an error introduced by the input interface.

\paragraph{Unique/Multiple class-multiplicity split.}
We use the partition used by SeqVLM and Z3D, with 66 Unique and 184 Multiple
queries. Following the SeqVLM evaluation code, we exclude wall, floor, and
ceiling instances, map the remaining scene-instance labels to NYU40 classes,
and count all scene instances in the target's class. A count of one is Unique;
a count greater than one is Multiple. This label is determined
from scene annotation and is independent of the VLM prediction or view
budget.

\paragraph{Efficiency accounting.}
We report mean image count, estimated image tokens, and VLM request time per
query. Image tokens are estimated from each input's dimensions using the
documented GPT-5.6 Sol high-detail rule,\footnote{\url{https://developers.openai.com/api/docs/guides/images-vision}}
excluding text, output, and reasoning tokens. These are estimates rather than
recorded API usage. Request time excludes downstream segmentation, RGB-D
lifting, and 3D instance assignment.

\section{Implementation Details}
\label{app:implementation}

The dense sweep uses the official \texttt{Qwen/Qwen3-VL-2B-Thinking},
\texttt{Qwen/Qwen3-VL-4B-Thinking}, and
\texttt{Qwen/Qwen3-VL-8B-Thinking} BF16 checkpoints, together with the official
\texttt{Qwen/Qwen3-VL-32B-Thinking-FP8} release. The additional Qwen endpoint uses
\texttt{Qwen3-VL-30B-A3B-Thinking}. All Qwen checkpoints are served with vLLM
\citep{kwon_vllm_2023} on one NVIDIA RTX PRO 6000 Blackwell Max-Q GPU (96~GB).
They use the checkpoint generation configuration and at most 20,480
new tokens, and return normalized $[0,1000]$ $x,y$ coordinates. GPT-5.6 denotes
\texttt{gpt-5.6-sol} \citep{openai_gpt56_sol_2026}, accessed through the
Responses API with low reasoning effort, no explicit temperature, and at most
1,024 output tokens; it returns native $x,y$ image coordinates. Gemini denotes
\texttt{gemini-3.8-flash}, accessed through the Interactions API with low
thinking level, high media resolution, no explicit temperature, top-$p$, or
top-$k$, and at most 8,192 output tokens; it returns normalized $[0,1000]$
$y,x$ coordinates. All normalized outputs are converted to native $x,y$ image
coordinates before the shared downstream pathway. CLIP ranking uses
PE-Core-bigG-14-448 with \texttt{meta} pretrained weights.

All budget conditions use the original images without client-side resizing.
Image-processing settings are fixed across budgets: Qwen retains the same
per-image resolution and visual-token allocation, while GPT and Gemini use
their respective high-detail settings.

We use \texttt{facebook/sam3}. Masks smaller than 64 pixels are rejected and
the selected mask is eroded by 5 pixels before valid-depth filtering. Lifted
points are voxelized at 0.02 m. Mask3D ScanNet200 proposals with confidence below 0.2 are
discarded; the remaining proposals are matched to the lifted points at 0.05 m
voxel resolution. These settings are
fixed across evidence interfaces.

\paragraph{Repeated runs.}
Results are means $\pm$ sample standard deviation over three runs (seeds 0, 1,
and 2) for each Qwen model at Top-3/6/12/24 and over five runs for GPT and
Gemini at every budget, including Full. SigLIP2 uses one run per condition; in
relevance order, the Qwen models have three runs and GPT and Gemini one.
Qwen3-VL-2B at Full, Qwen3-VL-30B-A3B, and the field-of-view and
shuffled-order controls of Appendix~\ref{app:stress} use one run.

\paragraph{SigLIP2 view selector.}
We rank the same stride-30 pool using
\nolinkurl{google/siglip2-so400m-patch14-384}, revision
\texttt{e8e4872}, with cosine similarity. Descriptions use
the native 64-token limit; two are truncated. The selected views are presented in
chronological order, and the VLM and downstream settings are unchanged.
Table~\ref{tab:selector} gives the grounding accuracy of all six models at the
four budgets, with one run per condition.

\paragraph{Target coverage across budgets.}
Target-visible recall from the same
stride-30 pool is 90.0/94.0/98.4/100.0\% for CLIP and
86.4/95.6/99.6/100.0\% for SigLIP2 at Top-3/6/12/24. SigLIP2 has lower recall at Top-3, higher recall at Top-6 and
Top-12, and the same complete coverage at Top-24. Neither selector therefore
dominates across all budgets. At Top-6, the two selectors
share 63.1\% of the frames on average; for GPT, direct 2D Acc@0.50 is 65.2 with
SigLIP2 and $66.4\pm1.0$ with CLIP, and final 3D
Acc@0.50 is 58.8 and $60.6\pm0.9$: the higher recall of SigLIP2 does not improve
grounding accuracy, separating target coverage from the usefulness of the
selected evidence for grounding.

\section{Grounding Prompt and Output Schema}
\label{app:prompt}

Every request uses the system message \texttt{Return only the requested JSON
object.} The user content contains, for each observation in presentation order,
its metadata header followed by its image bytes, and then one complete grounding
template below. In the templates, \verb|<<QUERY>>| is replaced by the ScanRefer
expression and \verb|<<FRAME_LINES>>| by the presented frame metadata. View
budgets change only these observation blocks and frame lines; the prompt wording
is otherwise fixed.

\paragraph{GPT-5.6 native-pixel prompt.}
This is the complete user-text template supplied to GPT-5.6.

\begin{lstlisting}[basicstyle=\ttfamily,breaklines=true,breakatwhitespace=false]
ScanNet color-frame grounding task.

Target description:
"<<QUERY>>"

You will receive sampled original color frames from the ScanNet scene. Each image is preceded by image_index, timestamp_sec, and ScanNet source_frame.

Please do all of the following carefully:
1. Identify the target object described in the sentence.
2. Infer the object label/category name for the selected target object, such as chair, towel, picture, table, or cabinet.
3. Select the single frame/time where the target object is most clearly visible and best matches the description.
4. Give a 2D point (x, y) near the visual center of the target object in pixel coordinates of the selected image.
5. Give a tight 2D bounding box for the visible extent of the target object in pixel coordinates: [x_min, y_min, x_max, y_max].
6. In the JSON, `selected_frame_index` must be the `image_index` value of the selected frame.

Important instructions:
- The object_label should be the category name of the object you selected.
- Return a concise, visually segmentable object category, such as chair, table, or cabinet. Do not include attributes, relations, or explanatory phrases. The object_label will be used as the text prompt for downstream SAM3 segmentation.
- If the label is directly stated in the target description, use that label and set label_source="from_description".
- If the label is not directly stated, infer the best label from the description and visual evidence and set label_source="inferred".
- If there are multiple similar objects, use the relational description carefully to choose the correct one.
- The point should be near the visual center of the object.
- The bbox should tightly cover the visible extent of the object.
- The JSON fields must describe the same selected frame, point, bbox, and label.

Available frames:
<<FRAME_LINES>>

Output rules:
- Return exactly one valid JSON object.
- Do not output chain-of-thought.
- Do not output Markdown.
- The first character of your response must be {.
- The last character of your response must be }.

JSON format:
{
  "object_label": "string",
  "label_source": "from_description",
  "selected_timestamp_sec": 0.0,
  "selected_frame_index": 0,
  "point_2d": [0, 0],
  "bbox_2d_xyxy": [0, 0, 0, 0],
  "image_size": [0, 0],
  "confidence": 0.0,
  "reason": "one short sentence"
}
\end{lstlisting}

\paragraph{Qwen3-VL normalized-coordinate prompt.}
The following is the complete post-adaptation prompt supplied to every Qwen3-VL
checkpoint in the dense sweep.

\begin{lstlisting}[basicstyle=\ttfamily,breaklines=true,breakatwhitespace=false]
ScanNet color-frame grounding task.

Target description:
"<<QUERY>>"

You will receive sampled original color frames from the ScanNet scene. Each image is preceded by image_index, timestamp_sec, and ScanNet source_frame.

Please do all of the following carefully:
1. Identify the target object described in the sentence.
2. Infer the object label/category name for the selected target object, such as chair, towel, picture, table, or cabinet.
3. Select the single frame/time where the target object is most clearly visible and best matches the description.
4. Give a 2D point (x, y) near the visual center of the target object on a fixed 0-1000 coordinate canvas: x=0 is the left edge, x=1000 is the right edge, y=0 is the top edge, and y=1000 is the bottom edge.
5. Give a tight 2D bounding box for the visible extent of the target object on the same fixed 0-1000 coordinate canvas: [x_min, y_min, x_max, y_max].
6. In the JSON, `selected_frame_index` must be the `image_index` value of the selected frame.

Important instructions:
- The object_label should be the category name of the object you selected.
- Return a concise, visually segmentable object category, such as chair, table, or cabinet. Do not include attributes, relations, or explanatory phrases. The object_label will be used as the text prompt for downstream SAM3 segmentation.
- If the label is directly stated in the target description, use that label and set label_source="from_description".
- If the label is not directly stated, infer the best label from the description and visual evidence and set label_source="inferred".
- If there are multiple similar objects, use the relational description carefully to choose the correct one.
- The point should be near the visual center of the object.
- The bbox should tightly cover the visible extent of the object.
- Treat x and y independently when mapping the selected image onto the fixed 0-1000 canvas.
- Every point and bbox coordinate must be between 0 and 1000.
- Set image_size=[1000, 1000] to describe the coordinate canvas; do not guess the JPEG pixel dimensions.
- The JSON fields must describe the same selected frame, point, bbox, and label.

Available frames:
<<FRAME_LINES>>

Output rules:
- Return exactly one valid JSON object.
- Do not output chain-of-thought.
- Do not output Markdown.
- The first character of your response must be {.
- The last character of your response must be }.

JSON format:
{
  "object_label": "string",
  "label_source": "from_description",
  "selected_timestamp_sec": 0.0,
  "selected_frame_index": 0,
  "point_2d": [0, 0],
  "bbox_2d_xyxy": [0, 0, 0, 0],
  "image_size": [1000, 1000],
  "confidence": 0.0,
  "reason": "one short sentence"
}
\end{lstlisting}

\paragraph{Gemini normalized-coordinate prompt.}
This is the complete post-adaptation user-text template supplied to Gemini.
Relative to the GPT template, only the coordinate instructions and corresponding
JSON fields change. The adapter reorders the returned $y,x$ coordinates and
converts them to native pixels before the shared downstream pathway.

\begin{lstlisting}[basicstyle=\ttfamily,breaklines=true,breakatwhitespace=false]
ScanNet color-frame grounding task.

Target description:
"<<QUERY>>"

You will receive sampled original color frames from the ScanNet scene. Each image is preceded by image_index, timestamp_sec, and ScanNet source_frame.

Please do all of the following carefully:
1. Identify the target object described in the sentence.
2. Infer the object label/category name for the selected target object, such as chair, towel, picture, table, or cabinet.
3. Select the single frame/time where the target object is most clearly visible and best matches the description.
4. Give a 2D point near the visual center of the target object as [y, x], with both coordinates normalized to integers from 0 to 1000.
5. Give a tight 2D bounding box for the visible extent of the target object as [y_min, x_min, y_max, x_max], with all coordinates normalized to integers from 0 to 1000.
6. In the JSON, `selected_frame_index` must be the `image_index` value of the selected frame.

Important instructions:
- The object_label should be the category name of the object you selected.
- Return a concise, visually segmentable object category, such as chair, table, or cabinet. Do not include attributes, relations, or explanatory phrases. The object_label will be used as the text prompt for downstream SAM3 segmentation.
- If the label is directly stated in the target description, use that label and set label_source="from_description".
- If the label is not directly stated, infer the best label from the description and visual evidence and set label_source="inferred".
- If there are multiple similar objects, use the relational description carefully to choose the correct one.
- The point should be near the visual center of the object.
- The bbox should tightly cover the visible extent of the object.
- The JSON fields must describe the same selected frame, point, bbox, and label.

Available frames:
<<FRAME_LINES>>

Output rules:
- Return exactly one valid JSON object.
- Do not output chain-of-thought.
- Do not output Markdown.
- The first character of your response must be {.
- The last character of your response must be }.

JSON format:
{
  "object_label": "string",
  "label_source": "from_description",
  "selected_timestamp_sec": 0.0,
  "selected_frame_index": 0,
  "point_2d_yx": [0, 0],
  "bbox_2d_yxyx": [0, 0, 0, 0],
  "image_size": [1000, 1000],
  "confidence": 0.0,
  "reason": "one short sentence"
}
\end{lstlisting}

\section{Detailed View-Budget Results}
\label{app:complete}

Table~\ref{tab:complete_clip} gives, for every
model and budget with the CLIP view selector, the target-visible
recall, the image selection accuracy, the 2D bbox accuracy, and the 3D bbox
accuracy on all 250 queries and on the Unique and Multiple queries. The
values are means over the repeated runs.

\paragraph{Top-24 versus Full.}
For GPT and Gemini, Top-24 achieves comparable or higher accuracy
than Full while using substantially fewer images. On average,
Top-24 contains 23.8 images, compared with 67.2 for Full,
a reduction of 64.6\%, while retaining complete target visibility.
Mean 3D accuracy at Top-24 exceeds Full for both models:
61.6\% versus 60.9\% for GPT, a difference within run-to-run
variation, and 61.8\% versus 60.6\% for Gemini, with Top-24
performing better in all five runs. Direct 2D accuracy is also
higher at Top-24 for GPT (67.0\% versus 65.2\% at Full),
while remaining similar for Gemini (70.1\% versus 70.4\%;
Table~\ref{tab:complete_clip}).
Conversely, the compact Top-6 setting outperforms Full for
Qwen3-VL-2B and Qwen3-VL-30B-A3B
(Table~\ref{tab:full_endpoints}), further indicating that
the value of view preselection depends on the grounding VLM.

\begin{table}[H]
\centering
\caption{Complete results with the CLIP view selector, views in chronological order.}\label{tab:complete_clip}
\footnotesize\setlength{\tabcolsep}{2.5pt}
\resizebox{\ifdim\width>\linewidth\linewidth\else\width\fi}{!}{\begin{tabular}{@{}lrrrrrrrrrr@{}}
\toprule
 &  & & \multicolumn{2}{c}{2D bbox} & \multicolumn{6}{c}{3D bbox} \\
\cmidrule(lr){4-5}\cmidrule(lr){6-11}
 & \shortstack{Target-visible\\recall} & \shortstack{Image selection\\accuracy} & \multicolumn{2}{c}{All 250 queries} & \multicolumn{2}{c}{All 250 queries} & \multicolumn{2}{c}{Unique (66)} & \multicolumn{2}{c}{Multiple (184)} \\
\cmidrule(lr){4-5}\cmidrule(lr){6-7}\cmidrule(lr){8-9}\cmidrule(lr){10-11}
Budget & (\%) & (\%) & Acc@0.25 & Acc@0.50 & Acc@0.25 & Acc@0.50 & Acc@0.25 & Acc@0.50 & Acc@0.25 & Acc@0.50 \\
\midrule
\multicolumn{11}{@{}l}{\textit{Qwen3-VL-2B}} \\
Top-3 & \(90.0\) & \stat{76.7}{0.6} & \stat{38.4}{1.4} & \stat{14.3}{0.9} & \stat{50.0}{3.5} & \stat{45.5}{3.4} & \stat{77.8}{3.5} & \stat{71.7}{3.5} & \stat{40.0}{4.1} & \stat{36.1}{4.0} \\
Top-6 & \(94.0\) & \stat{75.3}{1.6} & \stat{37.3}{2.0} & \stat{14.5}{0.5} & \stat{46.7}{1.8} & \stat{41.9}{2.0} & \stat{70.7}{6.1} & \stat{64.6}{4.6} & \stat{38.0}{2.5} & \stat{33.7}{2.9} \\
Top-12 & \(98.4\) & \stat{69.2}{2.9} & \stat{28.4}{0.8} & \stat{9.3}{1.4} & \stat{40.4}{0.7} & \stat{35.7}{0.8} & \stat{62.1}{1.5} & \stat{56.6}{0.9} & \stat{32.6}{1.1} & \stat{28.3}{1.1} \\
Top-24 & \(100.0\) & \stat{64.0}{0.0} & \stat{23.7}{1.2} & \stat{7.9}{1.3} & \stat{35.6}{0.7} & \stat{31.6}{1.4} & \stat{54.0}{2.3} & \stat{50.0}{1.5} & \stat{29.0}{1.7} & \stat{25.0}{2.4} \\
Full\(^{\dagger}\) & \(100.0\) & \(59.6\) & \(22.4\) & \(6.8\) & \(32.0\) & \(29.6\) & \(48.5\) & \(45.5\) & \(26.1\) & \(23.9\) \\
\addlinespace[2pt]
\multicolumn{11}{@{}l}{\textit{Qwen3-VL-4B}} \\
Top-3 & \(90.0\) & \stat{80.5}{0.2} & \stat{51.2}{1.8} & \stat{30.8}{1.4} & \stat{55.5}{0.8} & \stat{49.2}{1.1} & \stat{81.3}{3.2} & \stat{75.3}{3.2} & \stat{46.2}{0.5} & \stat{39.9}{0.6} \\
Top-6 & \(94.0\) & \stat{78.9}{1.3} & \stat{48.9}{0.9} & \stat{23.2}{0.4} & \stat{54.9}{2.0} & \stat{49.3}{1.4} & \stat{79.3}{6.3} & \stat{72.7}{5.5} & \stat{46.2}{0.5} & \stat{40.9}{0.3} \\
Top-12 & \(98.4\) & \stat{78.5}{0.6} & \stat{33.5}{2.7} & \stat{13.2}{1.4} & \stat{47.1}{0.8} & \stat{42.5}{0.8} & \stat{70.2}{0.9} & \stat{64.6}{1.7} & \stat{38.8}{1.4} & \stat{34.6}{1.7} \\
Top-24 & \(100.0\) & \stat{76.8}{1.4} & \stat{29.2}{1.1} & \stat{9.1}{1.2} & \stat{44.4}{1.1} & \stat{39.9}{0.9} & \stat{64.6}{6.3} & \stat{59.6}{5.7} & \stat{37.1}{1.9} & \stat{32.8}{2.8} \\
\addlinespace[2pt]
\multicolumn{11}{@{}l}{\textit{Qwen3-VL-8B}} \\
Top-3 & \(90.0\) & \stat{79.2}{0.4} & \stat{52.8}{1.7} & \stat{28.9}{0.6} & \stat{55.3}{1.8} & \stat{49.3}{1.4} & \stat{81.8}{1.5} & \stat{75.8}{1.5} & \stat{45.8}{1.9} & \stat{39.9}{1.4} \\
Top-6 & \(94.0\) & \stat{81.1}{1.4} & \stat{51.3}{1.0} & \stat{24.4}{0.7} & \stat{55.5}{1.2} & \stat{50.3}{1.4} & \stat{78.8}{3.0} & \stat{73.2}{3.2} & \stat{47.1}{1.3} & \stat{42.0}{2.1} \\
Top-12 & \(98.4\) & \stat{81.5}{1.0} & \stat{43.6}{1.4} & \stat{18.9}{2.2} & \stat{52.1}{0.5} & \stat{46.9}{1.0} & \stat{69.7}{1.5} & \stat{65.2}{1.5} & \stat{45.8}{1.1} & \stat{40.4}{1.9} \\
Top-24 & \(100.0\) & \stat{80.3}{1.9} & \stat{33.7}{1.9} & \stat{13.9}{0.6} & \stat{49.7}{0.6} & \stat{44.0}{0.0} & \stat{70.2}{1.7} & \stat{64.6}{2.3} & \stat{42.4}{1.4} & \stat{36.6}{0.8} \\
\addlinespace[2pt]
\multicolumn{11}{@{}l}{\textit{Qwen3-VL-32B}} \\
Top-3 & \(90.0\) & \stat{81.1}{0.9} & \stat{67.2}{1.1} & \stat{52.0}{0.8} & \stat{59.9}{0.8} & \stat{54.0}{0.8} & \stat{85.4}{2.3} & \stat{79.3}{2.3} & \stat{50.7}{0.6} & \stat{44.9}{0.8} \\
Top-6 & \(94.0\) & \stat{81.6}{2.8} & \stat{64.7}{1.2} & \stat{48.9}{2.2} & \stat{60.7}{2.7} & \stat{55.2}{2.4} & \stat{86.4}{4.5} & \stat{80.3}{4.5} & \stat{51.4}{2.5} & \stat{46.2}{2.2} \\
Top-12 & \(98.4\) & \stat{83.2}{3.1} & \stat{62.1}{1.3} & \stat{39.2}{3.2} & \stat{57.7}{0.5} & \stat{52.0}{0.8} & \stat{76.8}{0.9} & \stat{71.7}{0.9} & \stat{50.9}{0.8} & \stat{44.9}{1.4} \\
Top-24 & \(100.0\) & \stat{81.7}{0.6} & \stat{55.6}{1.4} & \stat{32.1}{2.6} & \stat{57.7}{2.2} & \stat{52.4}{2.4} & \stat{75.8}{1.5} & \stat{70.7}{1.7} & \stat{51.3}{2.6} & \stat{45.8}{3.1} \\
\addlinespace[2pt]
\multicolumn{11}{@{}l}{\textit{GPT-5.6}} \\
Top-3 & \(90.0\) & \stat{79.8}{0.4} & \stat{68.3}{0.4} & \stat{62.6}{1.0} & \stat{62.7}{0.7} & \stat{56.9}{0.5} & \stat{87.9}{1.1} & \stat{81.8}{1.1} & \stat{53.7}{1.0} & \stat{47.9}{0.8} \\
Top-6 & \(94.0\) & \stat{81.7}{0.7} & \stat{72.6}{1.4} & \stat{66.4}{1.0} & \stat{67.1}{1.1} & \stat{60.6}{0.9} & \stat{89.7}{1.7} & \stat{83.0}{1.3} & \stat{59.0}{0.9} & \stat{52.6}{0.8} \\
Top-12 & \(98.4\) & \stat{84.2}{0.9} & \stat{75.0}{1.0} & \stat{67.5}{1.2} & \stat{69.3}{1.4} & \stat{62.2}{1.0} & \stat{90.3}{0.8} & \stat{83.0}{0.7} & \stat{61.7}{1.7} & \stat{54.8}{1.2} \\
Top-24 & \(100.0\) & \stat{84.0}{1.1} & \stat{74.5}{1.0} & \stat{67.0}{1.8} & \stat{68.2}{1.5} & \stat{61.6}{1.4} & \stat{89.4}{0.0} & \stat{83.3}{0.0} & \stat{60.5}{2.1} & \stat{53.8}{1.8} \\
Full & \(100.0\) & \stat{82.8}{1.0} & \stat{72.6}{1.9} & \stat{65.2}{1.3} & \stat{67.2}{1.2} & \stat{60.9}{1.6} & \stat{88.8}{1.7} & \stat{83.0}{0.7} & \stat{59.5}{1.6} & \stat{52.9}{2.1} \\
\addlinespace[2pt]
\multicolumn{11}{@{}l}{\textit{Gemini 3.8 Flash}} \\
Top-3 & \(90.0\) & \stat{81.0}{0.4} & \stat{69.4}{0.6} & \stat{63.4}{0.7} & \stat{62.9}{0.2} & \stat{56.0}{0.3} & \stat{85.2}{0.7} & \stat{79.1}{0.7} & \stat{54.9}{0.4} & \stat{47.7}{0.2} \\
Top-6 & \(94.0\) & \stat{81.3}{0.5} & \stat{72.1}{0.5} & \stat{67.0}{0.5} & \stat{66.3}{0.7} & \stat{59.9}{0.5} & \stat{86.4}{0.0} & \stat{80.3}{0.0} & \stat{59.1}{0.9} & \stat{52.6}{0.7} \\
Top-12 & \(98.4\) & \stat{85.6}{0.6} & \stat{73.3}{1.0} & \stat{68.3}{1.4} & \stat{68.2}{1.0} & \stat{61.7}{1.0} & \stat{85.5}{0.8} & \stat{79.4}{0.8} & \stat{62.0}{1.2} & \stat{55.3}{1.1} \\
Top-24 & \(100.0\) & \stat{86.4}{0.3} & \stat{75.4}{0.2} & \stat{70.1}{1.3} & \stat{68.2}{0.5} & \stat{61.8}{0.5} & \stat{86.1}{0.7} & \stat{80.0}{0.7} & \stat{61.8}{0.9} & \stat{55.3}{0.9} \\
Full & \(100.0\) & \stat{85.0}{0.7} & \stat{74.5}{0.3} & \stat{70.4}{0.3} & \stat{66.7}{0.3} & \stat{60.6}{0.5} & \stat{86.1}{0.7} & \stat{80.0}{0.7} & \stat{59.8}{0.4} & \stat{53.6}{0.5} \\
\addlinespace[2pt]
\multicolumn{11}{@{}l}{\textit{Qwen3-VL-30B-A3B (MoE)\(^{\dagger}\)}} \\
Top-6 & \(94.0\) & \(80.0\) & \(62.8\) & \(48.8\) & \(55.6\) & \(50.0\) & \(78.8\) & \(72.7\) & \(47.3\) & \(41.8\) \\
Full & \(100.0\) & \(73.6\) & \(42.0\) & \(26.8\) & \(44.4\) & \(40.4\) & \(63.6\) & \(57.6\) & \(37.5\) & \(34.2\) \\
\bottomrule
\end{tabular}}
\tabnote{Target-visible recall: the percentage of queries for which at least one input view shows the target; it depends on the view selector and the budget, not on the model. Image selection accuracy: the image selected by the model contains the target. Acc@0.25 and Acc@0.50: the predicted bbox has IoU \(\geq0.25\) or \(\geq0.50\) with the target, for the 2D bbox in the selected image and for the final 3D bbox; each cell is a percentage of the queries of its group. Unique: the target is the only object of its class in the scene. Multiple: the scene has another object of the same class. Values are means \(\pm\) sample SD over three runs (Qwen) or five runs (GPT, Gemini). Full: all sampled views of the scene. \(\dagger\) Single run.}
\end{table}

\begin{table}[H]
\centering
\caption{GPT-5.6 diagnostic metrics for Full/Top-6, field-of-view, and order
controls, from the first run. Image count, estimated image tokens, and VLM request time are averaged
over queries. Token estimates follow Appendix~\ref{app:evaluation}.}
\label{tab:gpt_complete}
\begin{tabular}{lrrrr}
\toprule
Condition & Images & \shortstack{Est. image\\tokens} & VLM sec. & Recall \\
\midrule
Full, chronological & 67.2 & 101.4k & 14.9 & 100.0 \\
Top-6, chronological & 6.0 & 9.0k & 9.1 & 94.0 \\
Full, shuffled, timestamps & 67.2 & 101.4k & 14.5 & 100.0 \\
Full, shuffled, no timestamps & 67.2 & 101.4k & 15.3 & 100.0 \\
Full, center-50 & 67.2 & 50.9k & 31.2 & 99.6 \\
Top-6, center-50 & 6.0 & 4.5k & 11.2 & 92.4 \\
\bottomrule
\end{tabular}

\begin{tabular}{lrrrrr}
\toprule
Condition & 2D@.25 & 2D@.50 & Point & 3D@.25 & 3D@.50 \\
\midrule
Full, chronological & 74.0 & 65.2 & 65.6 & 68.0 & 62.4 \\
Top-6, chronological & 72.8 & 66.0 & 64.0 & 67.2 & 60.4 \\
Full, shuffled, timestamps & 74.0 & 66.8 & 66.8 & 66.4 & 59.6 \\
Full, shuffled, no timestamps & 72.4 & 64.0 & 64.0 & 65.2 & 58.4 \\
Full, center-50 & 71.2 & 64.4 & 64.0 & 64.0 & 58.0 \\
Top-6, center-50 & 69.6 & 64.0 & 63.2 & 62.4 & 56.4 \\
\bottomrule
\end{tabular}
\end{table}

\noindent\begin{minipage}{\textwidth}
\subsection{Qualitative 2D--3D disagreement}
\label{app:2d3d_example}

\begin{figure}[H]
\centering
\includegraphics[width=\linewidth]{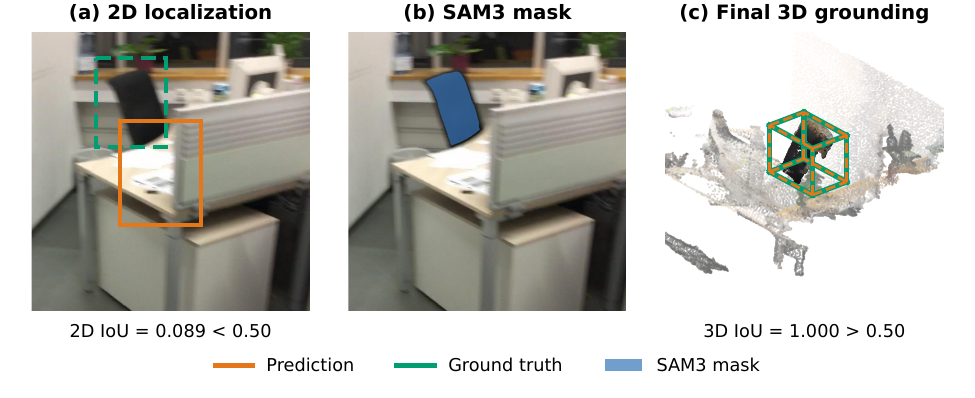}
\caption{A below-threshold 2D box yielding correct final 3D grounding with
Qwen3-VL-32B (FP8) and CLIP Top-6. The query is: \emph{``the chair is
pulled into the desk. the chair has a wall behind it. the couch is in the
background past it.''} (a) The predicted box overlaps only a small part of
the target's visible GT box (2D IoU 0.089).
(b) The filtered SAM3 mask used for lifting covers the visible chair back.
(c) The matched proposal's official aligned 3D box coincides with the GT box
(3D IoU $\approx 1.000$). Panels (a, b) use the same display-only image crop;
panel (c) shows the local scene point cloud.}
\label{fig:qwen32b_2d3d_chair}
\end{figure}
\end{minipage}

\subsection{Qualitative view-budget comparisons}
\label{app:budget_qualitative}
\begin{figure}[p]
\centering
\includegraphics[width=\textwidth,height=0.79\textheight,keepaspectratio]{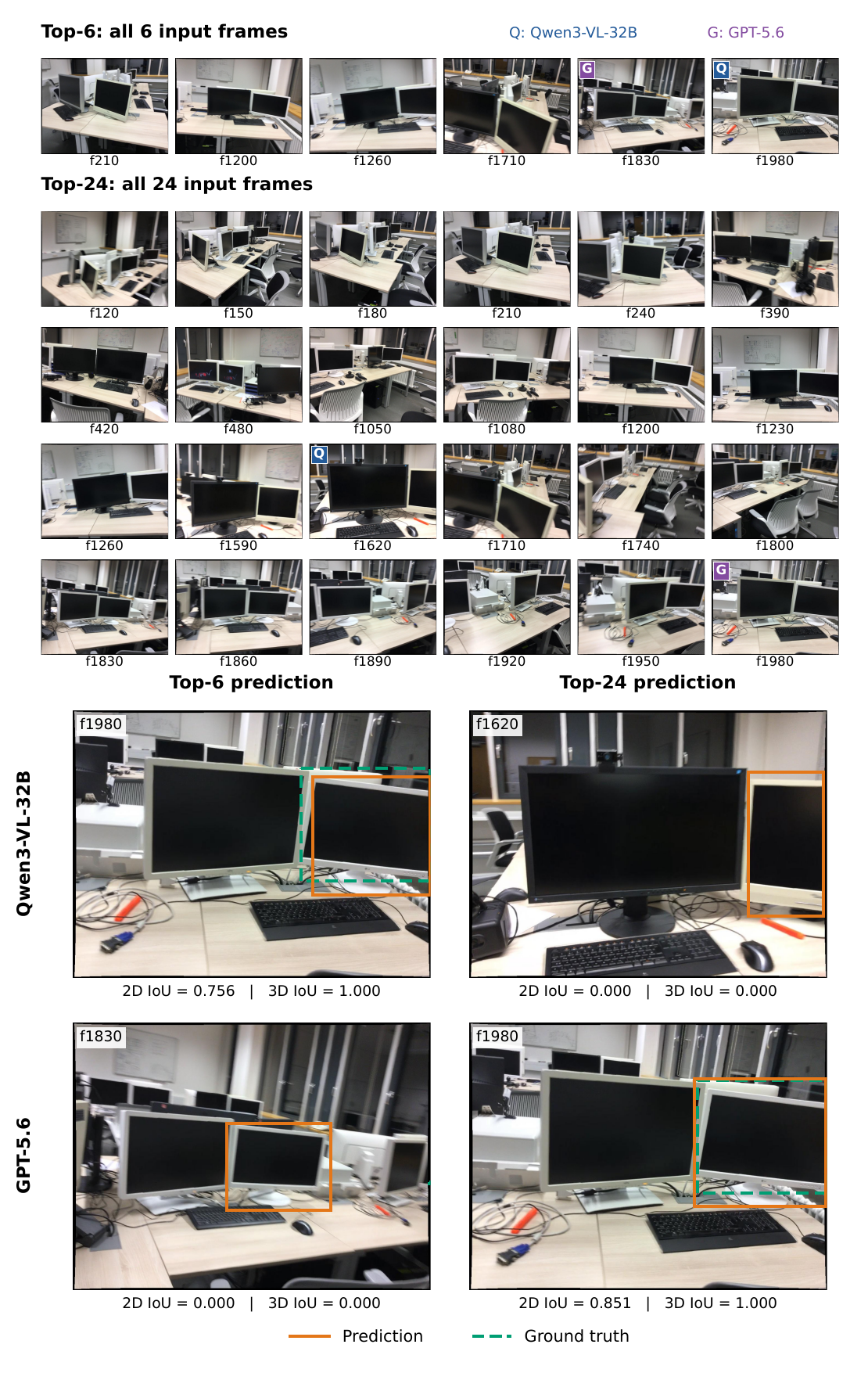}
\caption{Opposite view-budget changes for the query \emph{``this is a
rectangular flat panel monitor. it is the last monitor on the right in the
front row of monitors.''} Qwen changes from correct to incorrect final 3D
grounding, while GPT changes from incorrect to correct. The target is already
clearly visible in Top-6: frame 1980, selected by Qwen at Top-6 and GPT at
Top-24, belongs to both inputs. The target is absent from Qwen's selected
Top-24 frame; only 15 target pixels occur at the far right edge of GPT's
selected Top-6 frame.}
\label{fig:budget_monitor}
\end{figure}

\begin{figure}[p]
\centering
\includegraphics[width=\textwidth,height=0.79\textheight,keepaspectratio]{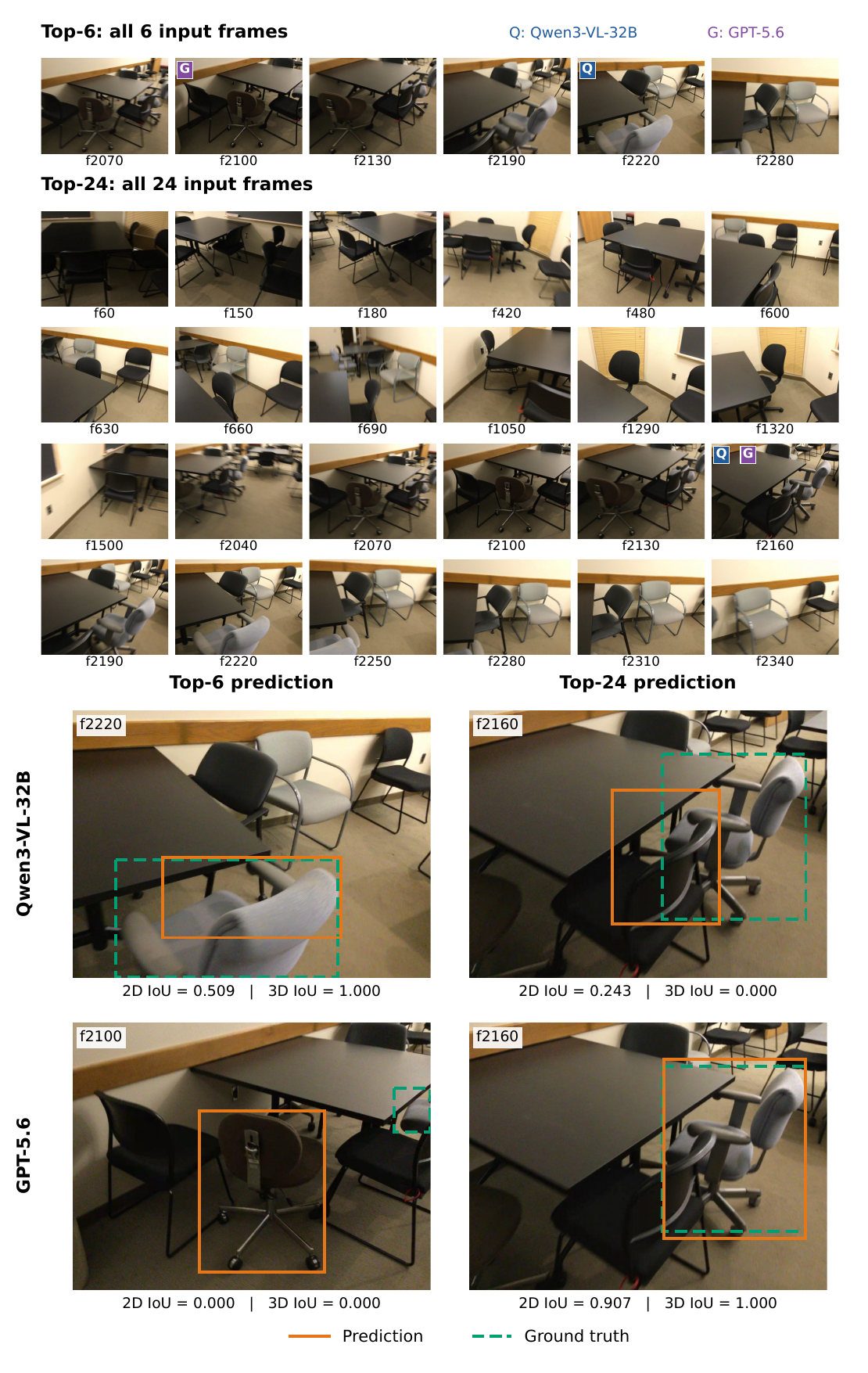}
\caption{Opposite view-budget changes for the query \emph{``the gray
padded chair is on rollers. it is the only rolling chair at the table.''}
The target is visible in every Top-6 input frame. Qwen changes from correct
to incorrect final 3D grounding, while GPT changes from incorrect to correct.
At Top-24, both models select the same frame (2160), but their predicted boxes
locate different regions. The complete inputs and the selected-frame
predictions separate the change in available observations from the change in
localization.}
\label{fig:budget_chair}
\end{figure}

Figures~\ref{fig:budget_monitor} and~\ref{fig:budget_chair} show the complete
Top-6 and Top-24 inputs for two queries, followed by the selected-frame
predictions of Qwen3-VL-32B (FP8) and GPT-5.6. The models receive identical
inputs at each budget, and Top-6 is a subset of Top-24. Thumbnails follow the
actual presentation order, left to right and then top to bottom; labels
\texttt{fN} identify ScanNet source frames. Q and G mark the frames selected by
Qwen and GPT, respectively. These markers and the prediction/GT overlays are
for visualization only. Correctness uses IoU~$\geq0.50$.

\FloatBarrier
\section{Field-of-View and Shuffled-Order Controls}
\label{app:stress}

\paragraph{Center crop.}
We center-crop every image in the stride-30 pool to 50\% of its original area.
For Top-6, CLIP ranking is recomputed on the cropped images, so the selected
frames can differ from the uncropped Top-6 set. After VLM inference, predicted
coordinates are mapped back to the original image, and SAM3 operates on that
original image before the shared RGB-D lifting and Mask3D matching stages.
This gives GPT-5.6 target-visible recall of 99.6\% for full observation and
92.4\% for Top-6. Final
3D Acc@0.25/0.50 is 64.0/58.0 for full observation and 62.4/56.4 for Top-6.
Relative to the five-run means without cropping ($60.9\pm1.6$ for full
observation and $60.6\pm0.9$ for Top-6), center cropping lowers 3D Acc@0.50 by
2.9 points for full observation and by 4.2 points for Top-6. Full retains higher
target-visible recall under the narrower per-view field of view.

\paragraph{Shuffled order.}
With the same full image set in one shuffled ordering, GPT-5.6 final
3D Acc@0.50 is 59.6\% when timestamps are retained and 58.4\% when timestamps
are hidden, compared with $60.9\pm1.6$ over the five unshuffled runs (range
58.4--62.4). Direct 2D Acc@0.50 is 66.8 and 64.0, against $65.2\pm1.3$
without shuffling. Both controls were run once; Table~\ref{tab:gpt_complete}
lists them next to the first run without the control.

\section{Paired Query Analysis}
\label{app:paired}

Table~\ref{tab:paired_means} gives the paired query counts underlying
Section~\ref{sec:query_changes}. We pair predictions by scene, target object,
and annotation ID within each run, and count wrong-to-correct changes (gains)
and correct-to-wrong changes (losses) in final 3D correctness, separately for
queries whose targets are already visible in the smaller input and for queries
whose targets are previously unseen. From Top-6 to Top-24, GPT and Gemini have
a small net loss on the 235 already-visible targets and gain on the 15
previously unseen targets, whereas the Qwen models have a net loss of 9 to 26
queries on the already-visible targets.

\begin{table}[H]
\centering
\caption{Mean numbers of gains and losses in final 3D correctness between two budgets, for queries whose targets are already visible in the smaller input and for queries whose targets are previously unseen. In the Top-24 $\to$ Full rows every target is visible in both inputs, and the split is by Unique and Multiple.}\label{tab:paired_means}
\footnotesize
\begin{tabular}{@{}llrrrr@{}}
\toprule
Expansion & Targets in the smaller input & Queries & Gains & Losses & Net \\
\midrule
\multicolumn{6}{@{}l}{\textit{Qwen3-VL-2B}} \\
Top-3 $\to$ Top-24 & already visible at Top-3 & 225 & 15.3 & 51.3 & \(-36.0\) \\
 & previously unseen & 25 & 1.3 & 0.0 & \(+1.3\) \\
Top-6 $\to$ Top-24 & already visible at Top-6 & 235 & 20.0 & 46.0 & \(-26.0\) \\
 & \quad of which Multiple & 169 & 16.0 & 32.3 & \(-16.3\) \\
 & previously unseen & 15 & 0.3 & 0.0 & \(+0.3\) \\
\addlinespace[2pt]
\multicolumn{6}{@{}l}{\textit{Qwen3-VL-4B}} \\
Top-3 $\to$ Top-24 & already visible at Top-3 & 225 & 16.3 & 42.7 & \(-26.3\) \\
 & previously unseen & 25 & 3.0 & 0.0 & \(+3.0\) \\
Top-6 $\to$ Top-24 & already visible at Top-6 & 235 & 16.7 & 41.3 & \(-24.7\) \\
 & \quad of which Multiple & 169 & 14.0 & 30.0 & \(-16.0\) \\
 & previously unseen & 15 & 1.0 & 0.0 & \(+1.0\) \\
\addlinespace[2pt]
\multicolumn{6}{@{}l}{\textit{Qwen3-VL-8B}} \\
Top-3 $\to$ Top-24 & already visible at Top-3 & 225 & 19.0 & 36.3 & \(-17.3\) \\
 & previously unseen & 25 & 4.0 & 0.0 & \(+4.0\) \\
Top-6 $\to$ Top-24 & already visible at Top-6 & 235 & 19.0 & 36.7 & \(-17.7\) \\
 & \quad of which Multiple & 169 & 16.0 & 28.0 & \(-12.0\) \\
 & previously unseen & 15 & 2.0 & 0.0 & \(+2.0\) \\
\addlinespace[2pt]
\multicolumn{6}{@{}l}{\textit{Qwen3-VL-32B}} \\
Top-3 $\to$ Top-24 & already visible at Top-3 & 225 & 16.3 & 24.3 & \(-8.0\) \\
 & previously unseen & 25 & 4.0 & 0.0 & \(+4.0\) \\
Top-6 $\to$ Top-24 & already visible at Top-6 & 235 & 18.7 & 27.3 & \(-8.7\) \\
 & \quad of which Multiple & 169 & 17.3 & 19.7 & \(-2.3\) \\
 & previously unseen & 15 & 1.7 & 0.0 & \(+1.7\) \\
\addlinespace[2pt]
\multicolumn{6}{@{}l}{\textit{GPT-5.6}} \\
Top-3 $\to$ Top-24 & already visible at Top-3 & 225 & 15.8 & 10.2 & \(+5.6\) \\
 & previously unseen & 25 & 6.2 & 0.0 & \(+6.2\) \\
Top-6 $\to$ Top-24 & already visible at Top-6 & 235 & 13.2 & 15.0 & \(-1.8\) \\
 & \quad of which Multiple & 169 & 12.8 & 14.8 & \(-2.0\) \\
 & previously unseen & 15 & 4.2 & 0.0 & \(+4.2\) \\
Top-6 $\to$ Full & already visible at Top-6 & 235 & 13.2 & 16.2 & \(-3.0\) \\
 & \quad of which Multiple & 169 & 12.8 & 15.8 & \(-3.0\) \\
 & previously unseen & 15 & 3.6 & 0.0 & \(+3.6\) \\
Top-24 $\to$ Full & all queries & 250 & 8.0 & 9.8 & \(-1.8\) \\
 & \quad Unique & 66 & 0.0 & 0.2 & \(-0.2\) \\
 & \quad Multiple & 184 & 8.0 & 9.6 & \(-1.6\) \\
\addlinespace[2pt]
\multicolumn{6}{@{}l}{\textit{Gemini 3.8 Flash}} \\
Top-3 $\to$ Top-24 & already visible at Top-3 & 225 & 17.6 & 10.0 & \(+7.6\) \\
 & previously unseen & 25 & 7.0 & 0.0 & \(+7.0\) \\
Top-6 $\to$ Top-24 & already visible at Top-6 & 235 & 8.8 & 9.8 & \(-1.0\) \\
 & \quad of which Multiple & 169 & 8.8 & 9.6 & \(-0.8\) \\
 & previously unseen & 15 & 5.8 & 0.0 & \(+5.8\) \\
Top-6 $\to$ Full & already visible at Top-6 & 235 & 10.6 & 13.0 & \(-2.4\) \\
 & \quad of which Multiple & 169 & 9.8 & 12.0 & \(-2.2\) \\
 & previously unseen & 15 & 4.0 & 0.0 & \(+4.0\) \\
Top-24 $\to$ Full & all queries & 250 & 8.2 & 11.4 & \(-3.2\) \\
 & \quad Unique & 66 & 0.8 & 0.8 & \(+0.0\) \\
 & \quad Multiple & 184 & 7.4 & 10.6 & \(-3.2\) \\
\bottomrule
\end{tabular}
\tabnote{Gain: the final 3D bbox is incorrect at the smaller budget and correct (IoU \(\geq0.50\)) at the larger one. Loss: the reverse. Net: gains minus losses. Values are mean numbers of queries over three runs (Qwen) or five runs (GPT, Gemini); predictions are paired within each run. Queries: the size of the group. Full was repeated for GPT and Gemini only.}
\end{table}
\clearpage
\raggedbottom
\section{Image Selection and Box Accuracy: Additional Analyses}
\label{app:additional}

Unless stated otherwise, values are means
$\pm$ sample standard deviations across three runs for Qwen and five runs for
GPT and Gemini, and differences are percentage points (pp). In the tables,
``visible at Top-6'' denotes the 235 already-visible queries.

\subsection{Image selection and box accuracy on already-visible queries}
Table~\ref{tab:rev_stage235_full} is the complete version of
Table~\ref{tab:rev_stage235} of the main text: it gives every value on the 235
already-visible queries with its standard deviation, for all six models and
both presentation orders.

\begin{table}[H]
\centering
\caption{Image selection accuracy, 2D bbox accuracy and 3D bbox accuracy at Top-6 and Top-24, and the change between them, under the two presentation orders on the 235 queries with targets visible at Top-6.}\label{tab:rev_stage235_full}
\footnotesize\setlength{\tabcolsep}{3pt}
\resizebox{\ifdim\width>\linewidth\linewidth\else\width\fi}{!}{\begin{tabular}{@{}llrrrrrrrrr@{}}
\toprule
 & & \multicolumn{3}{c}{Image selection accuracy} & \multicolumn{3}{c}{2D bbox Acc@0.50} & \multicolumn{3}{c}{3D bbox Acc@0.50} \\
\cmidrule(lr){3-5}\cmidrule(lr){6-8}\cmidrule(lr){9-11}
Model & \shortstack{Order of\\input views} & \shortstack{Top-6\\(\%)} & \shortstack{Top-24\\(\%)} & \shortstack{Top-24 minus\\Top-6 (pp)} & \shortstack{Top-6\\(\%)} & \shortstack{Top-24\\(\%)} & \shortstack{Top-24 minus\\Top-6 (pp)} & \shortstack{Top-6\\(\%)} & \shortstack{Top-24\\(\%)} & \shortstack{Top-24 minus\\Top-6 (pp)} \\
\midrule
Qwen3-VL-2B & Chronological & \stat{80.1}{1.7} & \stat{66.7}{0.7} & \stat{-13.5}{2.1} & \stat{15.5}{0.5} & \stat{8.2}{1.3} & \stat{-7.2}{0.9} & \stat{44.5}{2.1} & \stat{33.5}{1.4} & \stat{-11.1}{3.4} \\
 & Relevance & \stat{80.6}{2.8} & \stat{77.3}{3.0} & \stat{-3.3}{5.7} & \stat{15.0}{1.5} & \stat{14.6}{1.8} & \stat{-0.4}{2.1} & \stat{46.5}{2.8} & \stat{42.0}{3.1} & \stat{-4.5}{5.6} \\
\addlinespace[2pt]
Qwen3-VL-4B & Chronological & \stat{84.0}{1.4} & \stat{79.9}{1.8} & \stat{-4.1}{2.1} & \stat{24.7}{0.4} & \stat{9.6}{1.2} & \stat{-15.0}{0.9} & \stat{52.5}{1.5} & \stat{42.0}{1.0} & \stat{-10.5}{0.9} \\
 & Relevance & \stat{84.3}{1.1} & \stat{81.7}{2.6} & \stat{-2.6}{1.5} & \stat{27.0}{2.9} & \stat{20.3}{4.1} & \stat{-6.7}{5.8} & \stat{52.1}{3.3} & \stat{47.8}{1.7} & \stat{-4.3}{1.9} \\
\addlinespace[2pt]
Qwen3-VL-8B & Chronological & \stat{86.2}{1.5} & \stat{83.1}{1.9} & \stat{-3.1}{0.5} & \stat{26.0}{0.7} & \stat{14.5}{0.4} & \stat{-11.5}{0.4} & \stat{53.5}{1.5} & \stat{46.0}{0.0} & \stat{-7.5}{1.5} \\
 & Relevance & \stat{84.8}{0.2} & \stat{85.5}{2.0} & \stat{+0.7}{1.9} & \stat{26.2}{1.5} & \stat{22.0}{0.7} & \stat{-4.3}{2.0} & \stat{51.8}{2.7} & \stat{48.7}{0.7} & \stat{-3.1}{3.0} \\
\addlinespace[2pt]
Qwen3-VL-32B & Chronological & \stat{86.8}{3.0} & \stat{85.8}{0.5} & \stat{-1.0}{2.6} & \stat{52.1}{2.3} & \stat{34.2}{2.7} & \stat{-17.9}{4.5} & \stat{58.7}{2.6} & \stat{55.0}{2.3} & \stat{-3.7}{4.0} \\
 & Relevance & \stat{85.7}{0.9} & \stat{87.2}{2.2} & \stat{+1.6}{2.9} & \stat{52.1}{2.1} & \stat{48.1}{1.1} & \stat{-4.0}{1.0} & \stat{59.6}{0.7} & \stat{57.0}{0.9} & \stat{-2.6}{1.5} \\
\addlinespace[2pt]
GPT-5.6 & Chronological & \stat{86.9}{0.8} & \stat{86.2}{0.9} & \stat{-0.7}{1.1} & \stat{70.6}{1.1} & \stat{69.8}{1.7} & \stat{-0.9}{2.7} & \stat{64.5}{0.9} & \stat{63.7}{1.4} & \stat{-0.8}{2.1} \\
 & Relevance & \(86.0\) & \(85.5\) & \(-0.4\) & \(68.5\) & \(69.4\) & \(+0.9\) & \(62.1\) & \(60.9\) & \(-1.3\) \\
\addlinespace[2pt]
Gemini 3.8 Flash & Chronological & \stat{86.5}{0.6} & \stat{88.6}{0.4} & \stat{+2.1}{0.9} & \stat{71.2}{0.5} & \stat{72.1}{1.3} & \stat{+0.9}{1.3} & \stat{63.7}{0.6} & \stat{63.3}{0.6} & \stat{-0.4}{0.9} \\
 & Relevance & \(88.1\) & \(89.4\) & \(+1.3\) & \(73.2\) & \(73.6\) & \(+0.4\) & \(64.7\) & \(64.3\) & \(-0.4\) \\
\bottomrule
\end{tabular}}
\tabnote{All values are on the 235 queries whose targets are visible at both budgets. Each cell is a percentage of these queries. Image selection accuracy: the image selected by the model contains the target. Acc@0.50: the predicted bbox has IoU \(\geq0.50\) with the target, for the 2D bbox in the selected image and for the final 3D bbox. The change is Top-24 minus Top-6 in percentage points (pp), computed within each run. Values are means \(\pm\) sample SD over three runs for Qwen; for GPT/Gemini, over five runs in chronological order and one run in relevance order. Chronological order: views in the order they were recorded. Relevance order: views sorted by similarity to the query, most similar first. View selector: CLIP.}
\end{table}

Table~\ref{tab:rev_stage66} gives the same quantities on the 66 Unique queries,
in which the target is the only object of its class in the scene, so that no
added view can show a same-class distractor. The Qwen decrease in final 3D
accuracy in chronological order is at least as large as on all 235 queries.

\begin{table}[H]
\centering
\caption{Image selection accuracy, 2D bbox accuracy and 3D bbox accuracy at Top-6 and Top-24, and the change between them, under the two presentation orders on the 66 Unique queries, which have no same-class distractor.}\label{tab:rev_stage66}
\footnotesize\setlength{\tabcolsep}{3pt}
\resizebox{\ifdim\width>\linewidth\linewidth\else\width\fi}{!}{\begin{tabular}{@{}llrrrrrrrrr@{}}
\toprule
 & & \multicolumn{3}{c}{Image selection accuracy} & \multicolumn{3}{c}{2D bbox Acc@0.50} & \multicolumn{3}{c}{3D bbox Acc@0.50} \\
\cmidrule(lr){3-5}\cmidrule(lr){6-8}\cmidrule(lr){9-11}
Model & \shortstack{Order of\\input views} & \shortstack{Top-6\\(\%)} & \shortstack{Top-24\\(\%)} & \shortstack{Top-24 minus\\Top-6 (pp)} & \shortstack{Top-6\\(\%)} & \shortstack{Top-24\\(\%)} & \shortstack{Top-24 minus\\Top-6 (pp)} & \shortstack{Top-6\\(\%)} & \shortstack{Top-24\\(\%)} & \shortstack{Top-24 minus\\Top-6 (pp)} \\
\midrule
Qwen3-VL-2B & Chronological & \stat{91.4}{0.9} & \stat{76.3}{1.7} & \stat{-15.2}{1.5} & \stat{20.7}{4.9} & \stat{16.7}{1.5} & \stat{-4.0}{5.3} & \stat{64.6}{4.6} & \stat{50.0}{1.5} & \stat{-14.6}{4.4} \\
 & Relevance & \stat{94.4}{1.7} & \stat{90.9}{3.0} & \stat{-3.5}{4.6} & \stat{23.2}{5.7} & \stat{25.3}{5.3} & \stat{+2.0}{7.6} & \stat{70.7}{7.2} & \stat{61.6}{3.8} & \stat{-9.1}{8.4} \\
\addlinespace[2pt]
Qwen3-VL-4B & Chronological & \stat{93.9}{1.5} & \stat{90.9}{1.5} & \stat{-3.0}{0.0} & \stat{31.3}{4.6} & \stat{15.2}{1.5} & \stat{-16.2}{4.4} & \stat{72.7}{5.5} & \stat{59.6}{5.7} & \stat{-13.1}{6.3} \\
 & Relevance & \stat{94.4}{0.9} & \stat{92.4}{1.5} & \stat{-2.0}{1.7} & \stat{41.9}{3.2} & \stat{38.9}{4.6} & \stat{-3.0}{5.5} & \stat{74.2}{1.5} & \stat{70.2}{2.3} & \stat{-4.0}{3.5} \\
\addlinespace[2pt]
Qwen3-VL-8B & Chronological & \stat{96.5}{0.9} & \stat{92.9}{2.3} & \stat{-3.5}{1.7} & \stat{42.4}{3.0} & \stat{21.2}{0.0} & \stat{-21.2}{3.0} & \stat{73.2}{3.2} & \stat{64.6}{2.3} & \stat{-8.6}{4.6} \\
 & Relevance & \stat{93.4}{1.7} & \stat{94.9}{0.9} & \stat{+1.5}{2.6} & \stat{38.9}{3.2} & \stat{35.4}{4.6} & \stat{-3.5}{5.7} & \stat{71.7}{3.8} & \stat{70.7}{2.3} & \stat{-1.0}{5.7} \\
\addlinespace[2pt]
Qwen3-VL-32B & Chronological & \stat{94.4}{2.3} & \stat{91.9}{0.9} & \stat{-2.5}{3.2} & \stat{68.7}{5.3} & \stat{41.9}{5.7} & \stat{-26.8}{1.7} & \stat{80.3}{4.5} & \stat{70.7}{1.7} & \stat{-9.6}{6.1} \\
 & Relevance & \stat{94.9}{0.9} & \stat{95.5}{2.6} & \stat{+0.5}{1.7} & \stat{67.7}{0.9} & \stat{64.6}{1.7} & \stat{-3.0}{1.5} & \stat{80.8}{0.9} & \stat{78.8}{1.5} & \stat{-2.0}{0.9} \\
\addlinespace[2pt]
GPT-5.6 & Chronological & \stat{95.8}{1.3} & \stat{97.3}{1.7} & \stat{+1.5}{1.9} & \stat{88.2}{1.7} & \stat{84.8}{1.9} & \stat{-3.3}{2.9} & \stat{83.0}{1.3} & \stat{83.3}{0.0} & \stat{+0.3}{1.3} \\
 & Relevance & \(95.5\) & \(97.0\) & \(+1.5\) & \(87.9\) & \(90.9\) & \(+3.0\) & \(83.3\) & \(83.3\) & \(+0.0\) \\
\addlinespace[2pt]
Gemini 3.8 Flash & Chronological & \stat{93.6}{1.3} & \stat{97.9}{0.8} & \stat{+4.2}{2.0} & \stat{87.0}{0.8} & \stat{90.3}{0.8} & \stat{+3.3}{1.3} & \stat{80.3}{0.0} & \stat{80.0}{0.7} & \stat{-0.3}{0.7} \\
 & Relevance & \(95.5\) & \(98.5\) & \(+3.0\) & \(89.4\) & \(90.9\) & \(+1.5\) & \(80.3\) & \(80.3\) & \(+0.0\) \\
\bottomrule
\end{tabular}}
\tabnote{All values are on the 66 Unique queries: the target is the only object of its class in the scene, and it is visible at both budgets. Each cell is a percentage of these queries. Image selection accuracy: the image selected by the model contains the target. Acc@0.50: the predicted bbox has IoU \(\geq0.50\) with the target, for the 2D bbox in the selected image and for the final 3D bbox. The change is Top-24 minus Top-6 in percentage points (pp), computed within each run. Values are means \(\pm\) sample SD over three runs for Qwen; for GPT/Gemini, over five runs in chronological order and one run in relevance order. Chronological order: views in the order they were recorded. Relevance order: views sorted by similarity to the query, most similar first. View selector: CLIP.}
\end{table}

\subsection{Final 3D accuracy on all 250 queries under the two presentation orders}
Table~\ref{tab:rev_order250} gives the final 3D accuracy on all 250 queries under the two
presentation orders. At Top-6, the two orders are within the run-to-run variation for the Qwen
models. At Top-24, relevance ordering is higher than chronological ordering by 8.0/5.3/2.4
points for Qwen 2B/4B/8B; for Qwen 32B, the difference of 1.9 points is within the run-to-run
variation. GPT and Gemini have one run in relevance order.

\begin{table}[H]
\centering
\caption{3D bbox accuracy on all 250 queries under the two presentation orders.}\label{tab:rev_order250}
\footnotesize
\begin{tabular*}{\linewidth}{@{\extracolsep{\fill}}llrrr@{}}
\toprule
Model & \shortstack{Order of\\input views} & \shortstack{3D bbox Acc@0.50\\at Top-6 (\%)} & \shortstack{3D bbox Acc@0.50\\at Top-24 (\%)} & \shortstack{Top-24 minus\\Top-6 (pp)} \\
\midrule
Qwen3-VL-2B & Chronological order & \stat{41.9}{2.0} & \stat{31.6}{1.4} & \stat{-10.3}{3.3} \\
 & Relevance order & \stat{43.7}{2.6} & \stat{39.6}{2.8} & \stat{-4.1}{5.2} \\
\addlinespace[2pt]
Qwen3-VL-4B & Chronological order & \stat{49.3}{1.4} & \stat{39.9}{0.9} & \stat{-9.5}{0.8} \\
 & Relevance order & \stat{48.9}{3.1} & \stat{45.2}{1.6} & \stat{-3.7}{1.6} \\
\addlinespace[2pt]
Qwen3-VL-8B & Chronological order & \stat{50.3}{1.4} & \stat{44.0}{0.0} & \stat{-6.3}{1.4} \\
 & Relevance order & \stat{48.7}{2.6} & \stat{46.4}{0.4} & \stat{-2.3}{2.7} \\
\addlinespace[2pt]
Qwen3-VL-32B & Chronological order & \stat{55.2}{2.4} & \stat{52.4}{2.4} & \stat{-2.8}{4.0} \\
 & Relevance order & \stat{56.0}{0.7} & \stat{54.3}{0.6} & \stat{-1.7}{1.2} \\
\addlinespace[2pt]
GPT-5.6 & Chronological order & \stat{60.6}{0.9} & \stat{61.6}{1.4} & \stat{+1.0}{1.9} \\
 & Relevance order & \(58.4\) & \(58.4\) & \(+0.0\) \\
\addlinespace[2pt]
Gemini 3.8 Flash & Chronological order & \stat{59.9}{0.5} & \stat{61.8}{0.5} & \stat{+1.9}{0.7} \\
 & Relevance order & \(60.8\) & \(62.4\) & \(+1.6\) \\
\bottomrule
\end{tabular*}
\tabnote{3D bbox Acc@0.50: the percentage of the 250 queries whose final 3D bbox has IoU \(\geq0.50\) with the target. The change is Top-24 minus Top-6 in percentage points (pp), computed within each run. Both orders present the same selected images. Values are means \(\pm\) sample SD over three runs for Qwen; for GPT/Gemini, over five runs in chronological order and one run in relevance order. Chronological order: views in the order they were recorded. Relevance order: views sorted by similarity to the query, most similar first. View selector: CLIP.}
\end{table}

\subsection{Distribution of the 2D IoU}
\begin{figure}[H]
\centering
\includegraphics[width=\linewidth]{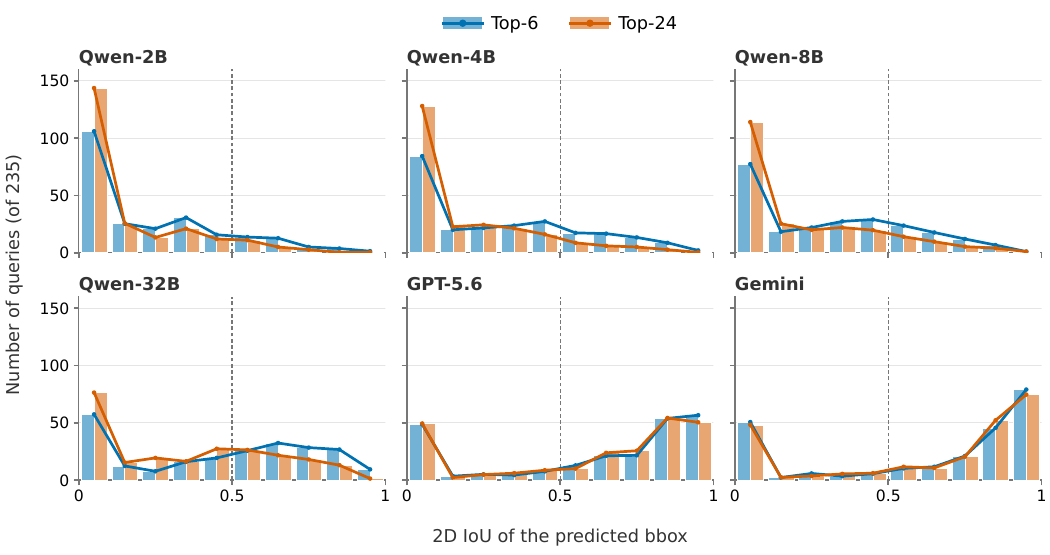}
\caption{Distribution of the 2D IoU between the predicted box and the target
box on the 235 already-visible queries at Top-6 and Top-24 (CLIP ranking,
chronological order). Each bin has a width of $0.1$, and a value on a boundary
belongs to the bin on its right, so the bins to the right of the dashed line
are the boxes counted as correct (IoU $\geq 0.50$). The first bin includes
IoU $=0$: the box does not overlap the target, or the selected image does not
show the target. Bars are means over three runs (Qwen) or five runs (GPT-5.6,
Gemini); the lines follow the bar heights.}
\label{fig:iou_hist}
\end{figure}

Figure~\ref{fig:iou_hist} shows the distribution of the 2D IoU on the 235
already-visible queries in chronological order. For Qwen 2B/4B/8B/32B, the mean
number of queries with an IoU of at least $0.5$ falls from $36/58/61/122$ at
Top-6 to $19/23/34/80$ at Top-24, and the number with an IoU below $0.1$ rises
from $106/84/77/57$ to $144/128/114/76$; this bin includes boxes that do not
overlap the target and selected images that do not show it. For Qwen 2B, 4B,
and 8B, the bin just below the threshold, from $0.4$ to $0.5$, also loses
queries, so the decrease in direct 2D accuracy is not confined to boxes near
the threshold. For Qwen 32B, the boxes that are no longer correct mostly keep a
partial overlap with the target: the number of queries with an IoU above $0$ and
below $0.5$ rises from $63$ to $92$, which includes the poor-overlap outcome
examined next. For GPT and Gemini, the two distributions nearly coincide.

\subsection{Poor overlap and final 3D outcome}
\begin{figure}[H]
\centering
\includegraphics[width=0.92\linewidth]{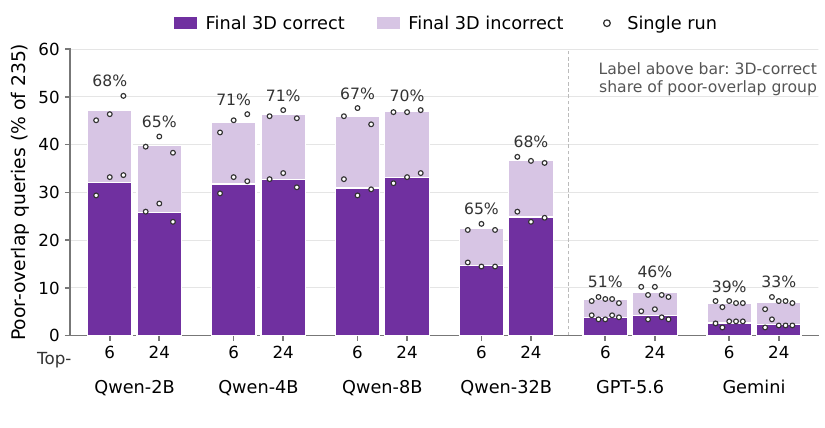}
\caption{Poor-overlap 2D outcomes and their final 3D outcome on the 235
already-visible queries (CLIP ranking, chronological order). Bar height is the
percentage of the 235 queries whose direct 2D outcome at Top-6 or Top-24 is
poor overlap. Each bar is split by whether the final 3D box of the same query
is correct (3D IoU $\geq 0.50$); the number above a bar is the 3D-correct
percentage within the poor-overlap group. Bars and numbers are means over
three runs (Qwen) or five runs (GPT-5.6, Gemini 3.8 Flash); dots are
individual runs.}
\label{fig:poor_overlap_3d}
\end{figure}

\begin{figure}[H]
\centering
\includegraphics[width=0.86\linewidth]{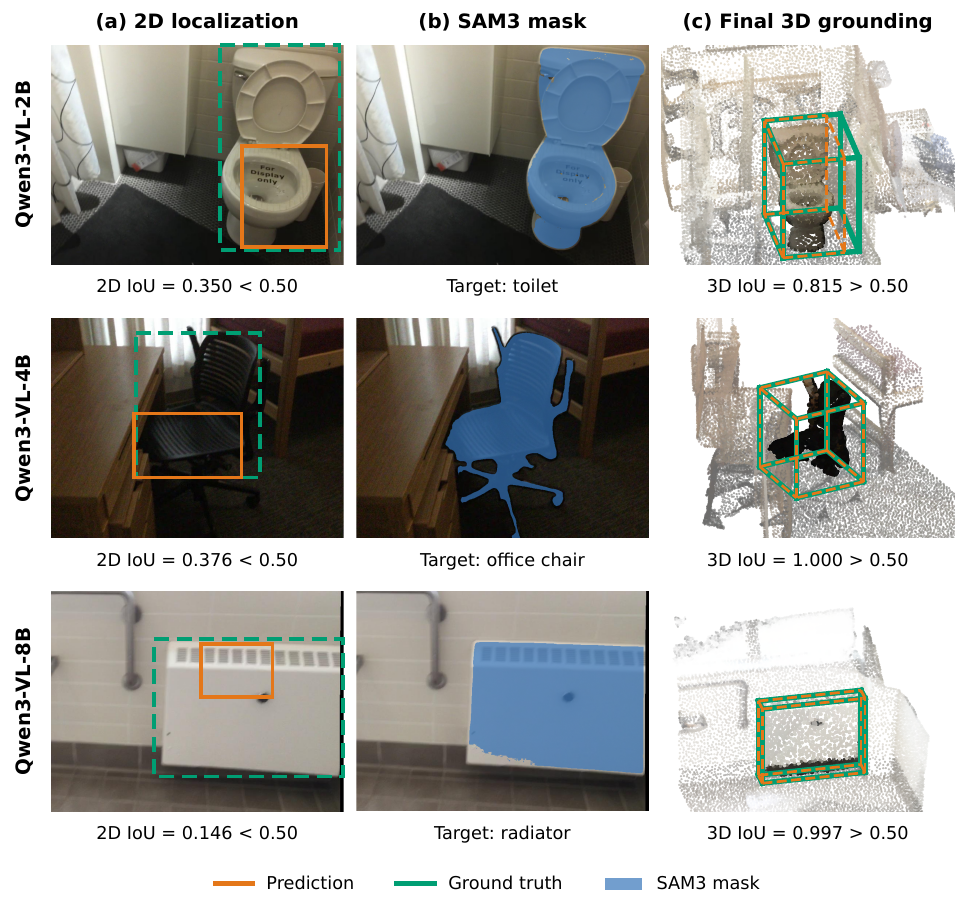}
\caption{Examples of a poor-overlap 2D box with a correct final 3D box for
Qwen3-VL-2B, 4B, and 8B (CLIP Top-24, chronological order, one run; one ScanRefer
query from a different scene per row). (a) Predicted (orange) and ground-truth
(green, dashed) 2D boxes in the selected image. (b) The selected SAM3 mask.
(c) Local scene points with the predicted (orange, dashed) and ground-truth
(green) 3D boxes. The 2D IoU is 0.350, 0.376, and 0.146, and the final 3D IoU
is 0.815, 1.000, and 0.997. The image crops are display-only and do not affect
evaluation. The rows are selected examples, not a random sample.}
\label{fig:qwen_small_2d3d}
\end{figure}

A 2D box counts as poor overlap when the selected image shows the target, the
box is not on a same-class distractor, and its IoU with the target box is
above $0$ and below $0.50$. Figure~\ref{fig:poor_overlap_3d} shows, on the 235
already-visible queries in chronological order, how often this outcome occurs and how
often the final 3D box of the same query is correct. For the four Qwen models,
65--71\% of the poor-overlap boxes yield the correct 3D instance at both
budgets, so a 2D box below the threshold does not imply a final 3D failure.
Figure~\ref{fig:qwen_small_2d3d} gives one example each for Qwen 2B, 4B, and 8B,
complementing the Qwen 32B example of Figure~\ref{fig:qwen32b_2d3d_chair}.

\subsection{Invalid outputs}
Table~\ref{tab:rev_invalid} counts the queries whose output is invalid JSON or
has no valid bbox in the Qwen Top-6 and Top-24 runs. They occur in $0$--$1.2\%$ of
queries per run, whereas the direct 2D accuracy of the Qwen models decreases by
$6.7$--$16.8$ pp on all 250 queries from Top-6 to Top-24. Ten of the twelve such outputs are
responses that never close the JSON, mostly repetition loops; the other two
contain valid JSON with a zero-area bounding box.

\begin{table}[H]
\centering
\caption{Number of invalid outputs in each run of the Qwen models.}\label{tab:rev_invalid}
\small
\begin{tabular*}{\linewidth}{@{\extracolsep{\fill}}lrr@{}}
\toprule
Model & Top-6 (run 1 / run 2 / run 3) & Top-24 (run 1 / run 2 / run 3) \\
\midrule
Qwen3-VL-2B & 0/0/1 & 2/0/0 \\
Qwen3-VL-4B & 0/0/0 & 0/0/0 \\
Qwen3-VL-8B & 0/0/0 & 1/0/0 \\
Qwen3-VL-32B & 1/0/0 & 2/3/2 \\
\bottomrule
\end{tabular*}
\tabnote{Each cell lists three counts, one for each of the three repeated runs of that model (the runs averaged in Table~\ref{tab:scale_sweep}). A count is the number of queries, out of 250, whose output is invalid JSON or has no valid bbox; these queries are scored as incorrect. Of the twelve such outputs, ten contain no complete JSON object and two have a zero-area bbox.}
\end{table}

\end{document}